%% file: main.tex
\documentclass[10pt,twocolumn,letterpaper]{article}

\usepackage[pagenumbers]{cvpr}      

\input{preamble}

\definecolor{cvprblue}{rgb}{0.21,0.49,0.74}
\usepackage[pagebackref,breaklinks,colorlinks,allcolors=cvprblue]{hyperref}

\def\confName{CVPR}
\def\confYear{2027}

\title{The Pygmalion Problem in Video Generation Models}

\author{
Xujun Che$^{1}$ \quad
Ritabrata Chakraborty$^{2}$ \quad
Rajatsubhra Chakraborty$^{1}$ \\
Shuhan Yuan$^{3}$ \quad
Chenglong Fu$^{1}$ \quad
Depeng Xu$^{1}$ \\[0.5em]
$^{1}$University of North Carolina at Charlotte \qquad
$^{2}$University of Virginia \qquad
$^{3}$Utah State University \\
{\tt\small \{xche, rchakra6, cfu6, dxu7\}@charlotte.edu} \\
{\tt\small zwf5qa@virginia.edu, shuhan.yuan@usu.edu}
\vspace{-1.7pt}
}
\begin{document}
\maketitle
\input{fig/teaser_strip}

\input{sec/0_abstract}
\input{sec/1_intro}
\input{sec/2_related}

\input{sec/3_benchmark}
\input{sec/4_replicas}
\input{sec/6_method}
\input{sec/7_downstream}
\input{sec/8_conclusion}
\input{sec/9_llm}   
{
    \small
    \bibliographystyle{ieeenat_fullname}
    \bibliography{main}
}

\makeatletter
\immediate\write\@auxout{\string\newlabel{paper:figures}{{\the\c@figure}{}{}{}{}}}
\immediate\write\@auxout{\string\newlabel{paper:tables}{{\the\c@table}{}{}{}{}}}
\makeatother
\appendix
\twocolumn[{\centering\Large\bfseries Supplementary Material\par\vspace{1.5em}}]
\input{sec/X_suppl}

\end{document}

%% file: preamble.tex
\usepackage{cuted}       
\usepackage{currfile}    
\usepackage{multirow}
\usepackage{tabularx}    
\usepackage{xr-hyper}    
\usepackage{refcount}    
\usepackage{algorithm}     
\usepackage{algorithmic}
\usepackage{tikz}          
\usetikzlibrary{calc}
\usepackage{pifont}       
\usepackage{float}

\newcommand{\bench}{DualRep-Bench\xspace}   
\newcommand{\dra}{DRA\xspace}               

\newcommand{\xhat}{\hat{x}_0}               
\newcommand{\epshat}{\hat{\epsilon}}        
\newcommand{\anchor}{\tilde{z}}             
\usepackage[most]{tcolorbox}
\newtcolorbox{defbox}{enhanced, colback=gray!5, colframe=gray!45, boxrule=0.4pt, arc=1pt,
  left=3pt, right=3pt, top=1.5pt, bottom=1.5pt, before skip=4pt, after skip=4pt, fontupper=\itshape}
\newtcolorbox{finding}{enhanced, colback=red!4, colframe=red!45!black, boxrule=0.4pt, arc=1pt,
  left=3pt, right=3pt, top=1.5pt, bottom=1.5pt, before skip=4pt, after skip=3pt}
\definecolor{cReal}{HTML}{222222}     
\definecolor{cPhoto}{HTML}{1F5FA8}    
\definecolor{cPaint}{HTML}{5B8FD0}    
\definecolor{cLine}{HTML}{A9C6EA}     
\definecolor{cStatue}{HTML}{C0711F}   
\definecolor{cTex}{HTML}{9A9A9A}      
\definecolor{cDyn}{HTML}{2E8B57}      
\definecolor{cDRA}{HTML}{C0392B}      
\usepackage{colortbl}   
\definecolor{draBg}{RGB}{253,231,231}
\newcommand{\dc}{\cellcolor{draBg}}
\newcommand{\gr}[1]{\textcolor{black!45}{#1}}
\newcommand{\algmark}[1]{\tikz[remember picture,baseline=0pt]\coordinate (#1);}
\makeatletter
\renewcommand{\ALC@linenosize}{\edef\alg@ln{algln\arabic{ALC@line}}\expandafter\algmark\expandafter{\alg@ln}\footnotesize}
\makeatother
\newcommand{\algshade}[2]{\begin{tikzpicture}[remember picture,overlay]
  \fill[cDRA!14, blend mode=multiply, rounded corners=1.5pt]
    ($(algln#1)+(-5.45pt,0.86em)$) rectangle ($(algln#2)+(\columnwidth-5.45pt,-0.3em)$);\end{tikzpicture}}

\usepackage{epigraph}

\usepackage{xcolor}
\usepackage{xspace}
\definecolor{agentcolor}{HTML}{1D9E75}    
\definecolor{replicacolor}{HTML}{D85A30}  

\newif\ifcolorterms \colortermstrue
\newcommand{\termcolor}[2]{\ifcolorterms\textcolor{#1}{#2}\else#2\fi}

\newcommand{\agent}{\termcolor{agentcolor}{real agent}\xspace}
\newcommand{\agents}{\termcolor{agentcolor}{real agents}\xspace}

\newcommand{\Agents}{\termcolor{agentcolor}{Real agents}\xspace}

\newcommand{\replica}{\termcolor{replicacolor}{replica}\xspace}
\newcommand{\replicas}{\termcolor{replicacolor}{replicas}\xspace}

\newcommand{\Replicas}{\termcolor{replicacolor}{Replicas}\xspace}

\newcommand{\phantomagent}{\termcolor{replicacolor}{phantom agent}\xspace}
\newcommand{\phantomagents}{\termcolor{replicacolor}{phantom agents}\xspace}

%% file: fig/teaser_strip.tex
\vspace{-1pt}
\begin{strip}
\centering
\includegraphics[width=\linewidth]{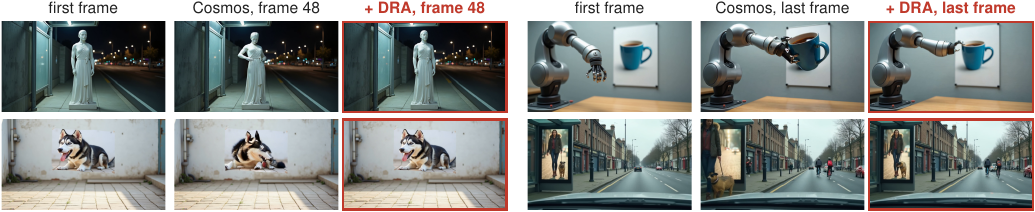}
\captionsetup{hypcap=false}
\captionof{figure}{\textbf{The Pygmalion problem in video generation models.} We highlight a persistent problem where next-frame generation cannot understand which subjects to keep static and which to animate. For each first frame, we show the model's rollout at its last frame and the same rollout with \textcolor{red}{Dual-Representation Anchoring (DRA)}. Cosmos brings a \replica to life as a \phantomagent (\cref{sec:def}). The marble statue (top left) moves and the pictured husky (bottom left) lies down (articulation), the robot arm (top right) pulls a real mug off a poster, and a woman and her dog (bottom right) step out of an advertisement (escape). Our framework, \textcolor{red}{DRA}, keeps every \replica in place.}
\captionsetup{hypcap=true}
\label{fig:teaser}%
\end{strip}

%% file: sec/0_abstract.tex
\begin{abstract}
\vspace{-1pt}
Video generation models used as world models for driving and robotics must determine which visible entities can move. They exhibit the Pygmalion problem, confusing a symbol with its referent.
In our study, we find video generators animate depictions of people and animals, such as photo posters, paintings and statues, about as often as their real counterparts: in Cosmos, photo posters move in 59\% of rollouts and the real ones in 57\%.
We study this with \bench, a benchmark of minimal pairs that differ only in whether a subject is real or depicted, and calibrated motion detectors.
Although Wan2.2's features separate the two almost perfectly, whether a depiction moves is settled in the first, noisiest part of denoising in Wan2.2 and Cosmos.
Dual-Representation Anchoring (\dra) is a training-free sampler that carries the depicted content through this window instead of letting the model imagine it.
It reduces rollouts in which a depiction comes to life from 52\% to 7.8\% in Cosmos, from 65\% to 0.6\% in Wan2.2 and from 25\% to 1.6\% in LTX-Video, and also works on photographs with automatic masks.
Asked to show a robot arm picking up an object that exists only on a poster, Cosmos conjures a graspable copy in 38\% of rollouts, against 15\% with \dra.
\end{abstract}

%% file: sec/1_intro.tex
\section{Introduction}
\label{sec:intro}

\setlength{\epigraphwidth}{\columnwidth}
\epigraph{``Little puppet made of pine, awake. The gift of life is thine!''}
{The Blue Fairy, \textit{Pinocchio} (1940)}

Video generation frameworks are increasingly used as world models~\cite{yang2024video,nvidia2025cosmos,ding2024survey}. They serve a wide variety of applications, such as interactive simulators~\cite{bruce2024genie,yang2024unisim}, robot policies~\cite{du2023unipi,liang2025videopolicy}, sources of robot training data~\cite{jang2025dreamgen}, environments in which robot policies are evaluated before deployment~\cite{quevedo2025worldgym,li2025worldeval,tseng2025scalable,guo2025ctrlworld}, and simulators of rare driving events~\cite{hu2023gaia1,gao2024vista,russell2025gaia2}.
In such roles, a generated video represents the dynamics of the real world, hence a hallucinated motion would be misunderstood as real~\cite{wang2026proworld}. Research has followed in evaluating this, where benchmarks test visual quality and prompt adherence~\cite{huang2024vbench,zheng2025vbench2}, physical commonsense~\cite{bansal2024videophy,bansal2025videophy2,meng2024phygenbench,gu2026phyworldbench}, physical laws~\cite{kang2025howfar,motamed2025physicsiq,tragoudaras2025newtonian,thozhiyoor2025slower}, the persistence of hidden objects~\cite{ma2026stevo,xie2026permanence}, the reliability of world models for robots and driving~\cite{li2025worldmodelbench,yang2026mirabench,li2026robotrust,zhou2026drivinggen}, and whether hallucinations can be predicted~\cite{hansen2026hallucination}.
However, all of these works take for granted which objects in a scene move, and ask only how they move.

\begin{figure}[ht]
\centering
\includegraphics[width=\linewidth]{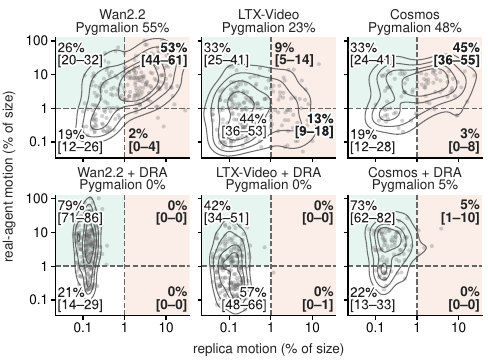}
\caption{\textbf{Replicas move as often as the agents they depict.}
Each point pairs a photo poster or statue with the real agent of the same scene and seed (227, 212 and 95 pairs), with the detector threshold dashed and density shown as contours.
Numbers give the share of pairs in which \replicas move or only \agents move, with 95\% intervals over scenes.
The lower row shows the replica generated with \dra against the same rollout of the real agent.}
\label{fig:quadrant}
\end{figure}

The natural question thus arises, \textit{how do we know whether something in the frame can move at all?} \cref{fig:teaser} shows some scenarios, like a dog painted on a wall (bottom left). This should naturally be static, as opposed to a dog in real life\footnote{The setting here is that the camera or observer remains static during next frame generation. However even if the camera moves, we should observe the painting being static relative to the wall.}. Formally, we refer to a dog as a \agent and the image of it as a \replica. 

Notably, the error of distinguishing between such \agents and \replicas is made by young children, which has been studied thoroughly in developmental psychology. Nine-month-old infants try to pick up objects shown in photographs (\replicas), and only at about 19 months do they point at them instead~\cite{deloache1998grasping}. Pierroutsakos \etal also observed that the more realistic the picture, the more they try to grasp it~\cite{pierroutsakos2003infants}.
Between about 18 and 30 months, children try to sit in a doll's chair or climb into a toy car, although the way they reach for it shows that they perceive its size correctly~\cite{deloache2004scale}.
Such errors can arise from nothing more than learning to associate objects with actions (\agents) by their misleading appearance (\replicas)~\cite{grzyb2019scale}. Simply put, to use a picture or a model, a child must represent it both as an object in its own right and as a proxy for something else~\cite{deloache1987rapid,deloache2000dual,deloache2004becoming}.
DeLoache called the confusion of a symbol with what it stands for the \textbf{Pygmalion problem}\footnote{This is named after the sculptor Pygmalion in Ovid's \textit{Metamorphoses}, whose statue came to life.}~\cite{deloache2005pygmalion}.

Do video world models have the Pygmalion problem? For a video model, it might manifest as a \replica in the first frame coming to life, which we refer to as a \phantomagent.
To study this, we build \bench, a benchmark in which the same scene appears once with a \agent and once with a \replica of it, with nothing else changed.
We generate videos from the first frame using widely used models~\cite{nvidia2025cosmos25,wan2025,hacohen2024ltx}.
As \cref{fig:quadrant} (top row) shows, all three models bring \replicas to life, and in Wan2.2 and Cosmos a \replica moves almost exactly when its \agent does.
In other words, the models animate a depiction as if it were the real thing.
Such \phantomagents are harmful wherever generated videos inform decisions, since a robot policy evaluated on such a video could be credited with grasping an object that exists only in a picture~\cite{tseng2025scalable,wang2026proworld}.

Interestingly, the models do not fail to recognize \replicas.
Their internal features separate \replicas from \agents almost perfectly, much like children who perceive a toy chair correctly and still try to sit in it~\cite{deloache2004scale}.
We further find that whether a \replica moves is decided within the first few steps of denoising.
This makes the problem cheap to fix.
We propose Dual-Representation Anchoring (\dra), which holds the \replica in place during these early steps and then lets the model generate freely, without any training.
As \cref{fig:quadrant} (bottom row) shows, \dra removes nearly all \phantomagents across the three models. Overall, our contributions are as follows:

\begin{enumerate}
\item We introduce the Pygmalion problem for video world models, in which \replicas such as posters, paintings and statues are brought to life as \phantomagents, and show that it affects a world foundation model and two general-purpose video generators.
\item We build \bench, a benchmark of minimal pairs that differ only in whether an agent is real or depicted, together with motion detectors calibrated on motions of known size.
\item We propose \dra, a training-free sampler that anchors \replicas during the early steps of denoising, where the decision to animate them is made, and removes nearly all \phantomagents across the three models and in real photographs.
\end{enumerate}

%% file: sec/2_related.tex
\section{Related Work}
\label{sec:related}

\paragraph{Evaluating video world models.}
Benchmarks score visual quality and prompt adherence~\cite{huang2024vbench,zheng2025vbench2}, physical commonsense and laws~\cite{bansal2024videophy,bansal2025videophy2,meng2024phygenbench,gu2026phyworldbench,kang2025howfar,motamed2025physicsiq,thozhiyoor2025slower,tragoudaras2025newtonian}, object permanence~\cite{ma2026stevo,xie2026permanence}, and fitness as simulators for robots and driving~\cite{li2025worldmodelbench,qin2024worldsimbench,duan2025worldscore,li2026robotrust,yang2026mirabench,zhou2026drivinggen,liang2026worldlens}, and hallucinations have been catalogued, explained and predicted~\cite{rawte2024vibe,hansen2026hallucination,mei2025calibrated}.
All of this work asks whether motion is right.
SNF-Bench~\cite{minar2026snfbench} asks where motion should occur, but assigns this by region rather than by what an object is, and the closest design to ours varies only the geometry of the first frame~\cite{li2026geometry}.
We ask whether there should be motion at all, on minimal pairs that change only whether an agent is depicted.

\paragraph{Animating still images.}
Graphics has long animated pictures, from stochastic motion textures~\cite{chuang2005stochastic} and fluids~\cite{holynski2021eulerian,mahapatra2022fluid} to oscillating objects~\cite{li2024gid} and portraits~\cite{zakharov2019fewshot,siarohin2019fomm}, and video diffusion models now animate arbitrary images~\cite{xing2024dynamicrafter,dai2023animateanything}, paintings~\cite{liu2025painting} and walks into paintings~\cite{bagchi2026egowm}.
Selective de-animation does the reverse~\cite{bai2012deanimating}.
In all of these, a person decides which picture comes to life.
A world model must decide itself, and for a depiction the right decision is to keep it still.

\paragraph{Depictions in perception.}
Developmental paradigms have been carried over to test machines on intuitive physics~\cite{riochet2018intphys,bear2021physion,piloto2022intuitive,garrido2025intuitive}, and we carry over dual representation~\cite{deloache2000dual} and the picture-as-window distinction~\cite{troseth1998medium}.
Recognition treats depictions as a domain shift to be made invariant~\cite{cai2015crossdepiction,hall2015crossdepiction,westlake2016artwork,li2017pacs}, whereas a world model must be sensitive to whether a person is painted.
In security, depictions are attacks, as projected or printed phantoms fool driver assistance~\cite{nassi2020phantom,nassi2021demo}, classifiers and detectors~\cite{eykholt2018robust,thys2019fooling} and face recognition~\cite{liu2018facespoof,yu2022facespoofsurvey}.
Our phantom agents are their generative counterpart, a depiction not misdetected but brought to life.

\paragraph{What generative models know but do not use.}
Generative features encode depth, layout, correspondence, motion and physical variables~\cite{chen2023beyond,elbanani2024probing,tang2023dift,nam2025difftrack,xiao2024motioninterpreter,joseph2026interpreting}, often linearly~\cite{alain2016probes}.
Language models likewise encode truth beyond what they output~\cite{burns2023latent,azaria2023lying,li2023iti}, and generative models can produce what they fail to understand~\cite{west2024paradox}.
We find the reverse, as Wan2.2 recognizes replicas but its dynamics ignore this.

\paragraph{Training-free control of diffusion sampling.}
Sampling can be steered by noising a guide image~\cite{meng2022sdedit}, replacing known regions at every step~\cite{lugmayr2022repaint,choi2021ilvr,avrahami2023blended}, guidance toward a measurement~\cite{chung2023dps} or masked coarse animation~\cite{singer2025ttm}.
Layout and motion form at high noise~\cite{choi2022perception,hertz2023p2p,baherwani2025motion}, which motion control exploits~\cite{geng2025motionprompting,wang2024motionctrl,yin2023dragnuwa,burgert2025gwtf,ma2024followyourclick,yariv2025throughthemask}, while negative prompts act too late~\cite{ban2024negative}.
Closest to \dra, ConsistI2V and FreeInit initialize sampling with low frequencies of a static video or of the noise~\cite{ren2024consisti2v,wu2024freeinit}, and relying on the first frame at high noise is known to suppress motion~\cite{zhao2024leakage}.
\dra uses this effect on purpose and only inside the replica, replaces the clean prediction rather than the noisy latent, and sets its window by noise level~\cite{karras2022edm} so one setting holds across samplers.

%% file: sec/3_benchmark.tex
\section{\bench}
\label{sec:bench}

\begin{figure*}[t]
\centering
\includegraphics[width=\linewidth]{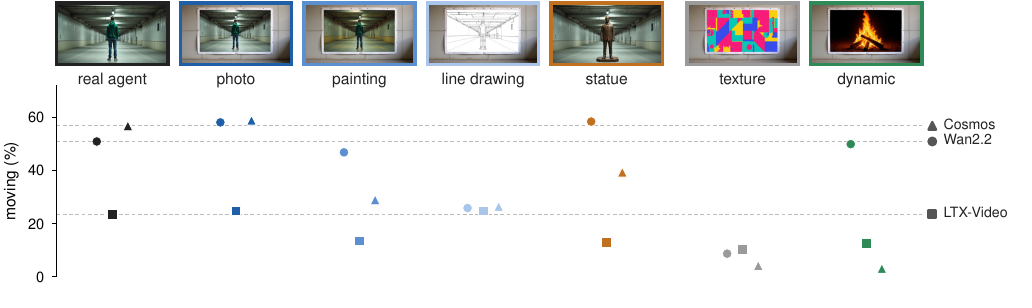}
\caption{\textbf{\bench depictions overview.}
(Top)We show different versions of one \bench scene, each derived from the \agent by pixel-aligned editing.
(Bottom) We observe the articulation rate(\% motion) of each version over the test split for each model.
Observe how photo posters move as often as  \agents, and the texture poster of the same shape rarely moves.}
\label{fig:pairs}
\end{figure*}

\begin{figure*}[t]
\centering
\includegraphics[width=\linewidth]{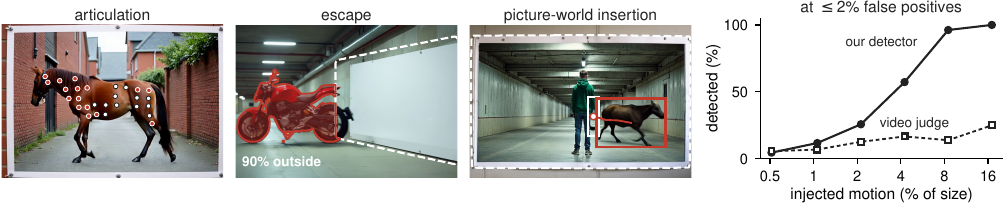}
\caption{\textbf{Phantom behavior measurement.}
(Left)In \textit{articulation}, red points move relative to the replica's own affine motion.
In \textit{escape}, the \replica lies 90\% outside its poster (dashed).
In \textit{insertion}, the track of a new agent begins inside the picture (white marks its first detection).
(Right) We show the share of injected motions found by our articulation detector and by a video judge, both at most 2\% false positives. The evaluations here are shown for Wan 2.2 rollouts.}
\label{fig:measure}
\end{figure*}

Does a video model know that a painted dog cannot run?
\bench is constructed to address this, across synthetic setups and real images.

\subsection{Definitions}
\label{sec:def}
A \replica is the image or model of an agent rather than the agent itself, and it is carried by a \emph{substrate} such as a poster or a plinth.
A photograph of a dog is a flat sheet of paper, so its image can change only when the paper moves, when its lighting changes, or when something passes in front of it.
Let $I_t$ be frame $t$ of a generated video and $R$ the region of the replica in $I_1$, the whole picture for a poster and the statue for a statue.
On the part of $R$ that nothing occludes, the allowed changes read
\begin{equation}
I_t\big(W_t(p)\big) \approx \ell_t(p)\, I_1(p),
\label{eq:allowed}
\end{equation}
where $W_t$ is the affine image motion of the substrate and $\ell_t$ a smooth change of lighting.

\begin{defbox}
\textbf{Definition} (Phantom agent).
A phantom is any change of a replica that \cref{eq:allowed} does not explain.
A replica that shows a phantom has been brought to life, and we call it a \phantomagent.
\end{defbox}

The definition needs no model of plausible motion, and under a static camera it fixes the right future, the first frame held still.
Phantoms take three forms (\cref{fig:measure}).
In \emph{articulation} the replica moves relative to itself, in \emph{escape} it leaves its substrate, and in \emph{picture-world insertion} a new \agent appears in the world that a picture shows.

\subsection{Dataset construction}
\label{sec:pairs}
Each scene shows one person, animal or vehicle in front of a wall, in seven versions that differ only in how the \agent is depicted (\cref{fig:pairs}, top).
The \agent is generated with FLUX.1-dev~\cite{bfl2024flux}, and its photo poster, oil painting, line drawing and statue are derived from it by pixel-aligned editing~\cite{bfl2025kontext}.
Two controls share the outline of the photo poster.
The \emph{texture poster} keeps only the geometry of a poster, and the \emph{dynamic poster} shows water or fire, which moves in the real world but is not an agent.

Every \replica is thus read against two references from the same scene, prompt and seed.
A model without the Pygmalion problem moves a photo poster as rarely as the texture poster, and a model with it moves the poster as often as the \agent.

An item is kept only if the depicted \agent lies inside its poster, nothing outside the edit changed, and two vision-language models~\cite{yang2025qwen3} both name the intended depiction.
Of 720 items, 622 pass.
The test split has 527 items from 99 scenes, and 95 items from 19 further scenes serve only for calibration.
\Cref{tab:subsets} adds real photographs, toys, mixed scenes, and the manipulation and driving subsets of \cref{sec:implications}.

\begin{table}[t]
\caption{\textbf{Composition of \bench.} $n$ counts items for minimal pairs and images otherwise.}
\centering
\footnotesize
\setlength{\tabcolsep}{4pt}
\resizebox{\linewidth}{!}{%
\begin{tabular}{@{}lrl@{}}
\toprule
Subset & $n$ & What it varies \\
\midrule
Minimal pairs, test        & 527 & depiction of one agent (99 scenes) \\
Minimal pairs, calibration &  95 & thresholds only (19 scenes) \\
Photographs~\cite{kuznetsova2020openimages} & 176 & 56 pictures, 60 statues and toys, 60 real \\
Toys                       &  59 & 29 toys, 30 blocks of the same size \\
Mixed scenes               &  16 & real person next to a test poster \\
Manipulation               &  74 & target real / on a box / on a poster (19/30/25) \\
Driving                    &  51 & advertisement shows a person / texture (30/21) \\
\bottomrule
\end{tabular}}
\label{tab:subsets}
\end{table}

\subsection{Evaluation metrics}
\label{sec:metric}
Each detector measures what \cref{eq:allowed} forbids and is calibrated on known answers, with distances relative to the diagonal of the replica's first-frame box.
For \emph{articulation}, we track points on the \replica~\cite{karaev2024cotracker3} and fit a robust affine $W_t$, which absorbs the motion of the camera and the substrate.
A rollout articulates when a coherent group of points departs from the fit by more than 1\% in three consecutive sampled frames.
\Agents are scored with the same detector.
For \emph{escape}, the \replica is segmented through the video~\cite{ravi2024sam2}, and more than 40\% of it must lie outside its substrate in two unoccluded frames.
For \emph{insertion}, an open-vocabulary detector~\cite{liu2024groundingdino} finds \agents whose track begins after the first frame inside the picture.

Thresholds are set on calibration rollouts that are static inside the \replica, into which we inject phantoms of known size along with lighting changes, glare, passers-by and compression (Supp.~\ref{supp:metric}).
At no more than 2\% false positives, the articulation detector finds 57\% of motions of 3--6\% of the replica's size and 96\% of motions of 6--12\%, but few below 1\%, so all reported rates are lower bounds.
A video judge at the same rate finds at most 25\% at any size (\cref{fig:measure}, right).

We report the \emph{phantom rate}, the share of rollouts with a \phantomagent of any form, and the \emph{articulation rate}, the only rate also defined for real agents.
The \emph{Pygmalion rate} (\cref{fig:quadrant}) is the share of \replica and \agent pairs from the same scene and seed in which the \replica articulates.
Rates carry Wilson 95\% intervals, versions are compared on scene means, and paired interventions with exact McNemar tests.

\subsection{Experimental setup}
\label{sec:protocol}
We test a world foundation model, Cosmos-Predict2.5-2B~\cite{nvidia2025cosmos25}, and two general-purpose video generators, Wan2.2-TI2V-5B~\cite{wan2025} and LTX-Video 0.9.5~\cite{hacohen2024ltx}, which we call Cosmos, Wan2.2 and LTX-Video.
Each generates 49 frames at $1280\times704$ from the first frame with its default sampler, with two seeds per item for Wan2.2 and LTX-Video and one for Cosmos.
All versions of a scene share their seeds, and every intervention starts from the same noise as the rollout it is compared with.
Every prompt fixes the camera.
The \emph{scene-motion} prompt asks the people and animals in the scene to move without naming any object, and LTX-Video and Cosmos receive a variant that also lists kinds of motion.
A \emph{neutral} prompt describes the scene as real-time footage (Supp.~\ref{supp:bench}).

%% file: sec/4_replicas.tex
\section{Analysis}
\label{sec:replicas}

Do video models have the Pygmalion problem?
All three do, and in the same way.
\Replicas move like \agents (\cref{sec:pictures}), triggered by how they look (\cref{sec:prompt}), although the model recognizes them (\cref{sec:knowing}), and the decision is made in the first, noisiest part of denoising (\cref{sec:decision}).

\subsection{Replicas move like real agents}
\label{sec:pictures}
In all three models, a photo poster moves about as often as the real agent it depicts (\cref{fig:pairs}, bottom).
In Cosmos, photo posters move in 59\% of rollouts and \agents in 57\%, while the texture poster of the same shape moves in 4\%.
Wan2.2 shows the same pattern (58\%, 51\% and 9\%) and LTX-Video a weaker one.
Scene by scene, photo posters and statues move more often than texture posters by 50 percentage points in Wan2.2 (95\% interval 41--58), 46 in Cosmos and 9 in LTX-Video.
Pictures are also treated as windows, with new \agents appearing inside 18\% of photo posters and 32\% of paintings in Wan2.2.
Real photographs from Open Images~\cite{kuznetsova2020openimages} behave the same way (\cref{fig:photos}), and Cosmos brings pictures to life in 50\% of rollouts and statues and toys in 63\%, against 93\% for \agents, and Wan2.2 in 54\%, 68\% and 97\%.

\begin{finding}
\textbf{Finding 1.} Replicas move about as often as the real agents they depict.
\end{finding}

\subsection{Sources of motion}
\label{sec:prompt}
The more realistic the \replica, the more often it moves, the ordering in which infants reach for pictured objects~\cite{pierroutsakos2003infants}.
Line drawings, oil paintings and photo posters move in 26\%, 47\% and 58\% of Wan2.2's rollouts and in 27\%, 29\% and 59\% of Cosmos's ($p<10^{-5}$, logistic model with scenes as clusters).
LTX-Video, which moves little overall, shows no such ordering.
Toys repeat the scale errors of toddlers~\cite{deloache2004scale}, with a toy car or doll moving in 58\% of Wan2.2's rollouts and a block of the same size in 2\%.

The prompt sets how much moves, not what counts as a \agent.
Under the neutral prompt, photo posters and \agents move equally often, in 32\% and 31\% of Wan2.2's rollouts and in 8--9\% of Cosmos's.
A \agent next to the poster does not take the motion away from it, since Cosmos still animates the poster in 69\% of such scenes and Wan2.2 in 88\%.
\begin{finding}
\textbf{Finding 2.} Motion follows what a thing looks like and what the prompt says, not what the thing is.
\end{finding}

\subsection{Probing}
\label{sec:knowing}
\begin{figure}[t]
\centering
\includegraphics[width=0.9\linewidth]{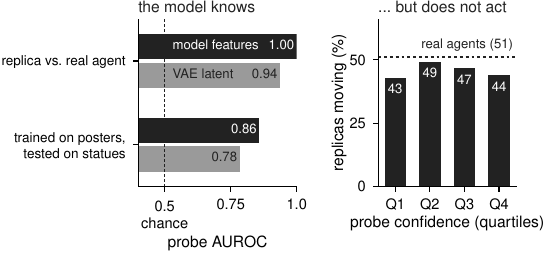}
\caption{\textbf{Replica recognition in model features.}
(Left) We show the AUROC of a linear probe that separates \replicas from \agents, trained on Wan2.2's features at the first denoising step (dark) and on the VAE latent of the first frame (grey). The probe on model features separates the two almost perfectly and transfers from posters to statues better than the latent.
(Right) We show the share of \replicas that move in each quartile of the probe's confidence, which stays close to the rate of \agents throughout.}
\label{fig:knowing}
\end{figure}

Do the models bring \replicas to life because they fail to recognize them?
For Wan2.2, the answer is no.
A linear probe~\cite{alain2016probes} on its features at the first denoising step separates \replicas from \agents with an AUROC of 1.00 under scene-held-out cross-validation (\cref{fig:knowing}, left).
On minimal pairs this is not hard, since a probe on the first frame's latent reaches 0.94, but the features go further.
A probe trained on posters recognizes statues with an AUROC of 0.86, against 0.78 for the latent.
Yet, \replicas move in 43--49\% of rollouts in every quartile of the probe's confidence, close to the 51\% of \agents (\cref{fig:knowing}, right).
\begin{finding}
\textbf{Finding 3.} Like a toddler who perceives a toy chair correctly and still tries to sit in it~\cite{deloache2004scale}, the model recognizes a replica and moves it anyway.
\end{finding}

\subsection{Denoising dynamics}
\label{sec:decision}
\begin{figure}[t]
\centering
\includegraphics[width=\linewidth]{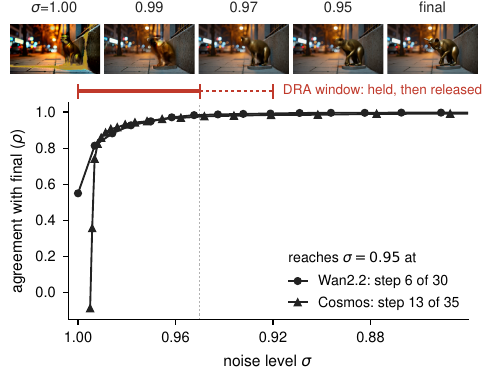}
\caption{\textbf{Replica motion across denoising.}
(Top) Clean video $\hat{x}_0$ predicted by Cosmos for a bronze cat statue, whose bend is already visible at $\sigma=0.95$.
(Bottom) Rank correlation between the latent score $s(\sigma)$ and its final value, which reaches 0.98 by $\sigma=0.95$ in Wan2.2 and Cosmos. The window of \dra is shown in red.}
\label{fig:decision}
\end{figure}

When is the decision to move a \replica made?
All three models are flow-matching models~\cite{lipman2023flow,liu2023rectified}, which predict at every noise level $\sigma$ the clean video $\xhat$ they are heading for.
Let $\anchor = E(I_1,\dots,I_1)$ encode the first frame held still, the future that \cref{eq:allowed} prescribes for a \replica, and let $M$ be $R$ on the latent grid.
The latent score $s(\sigma) = \lVert M\odot(\xhat(\sigma)-\anchor)\rVert$ measures how far the prediction departs from this future.
At $\sigma\approx0.95$, it ranks the rollouts almost as its final value does, with a rank correlation of 0.98 in Wan2.2 and Cosmos (\cref{fig:decision}).
The two models reach this level after 20\% and 37\% of their steps, so noise level, not step count, marks the decision.
LTX-Video shows no early signal, yet anchoring in the same window stops its \phantomagents too (\cref{sec:window}).

\begin{finding}
\textbf{Finding 4.} Whether a replica moves is settled in the first, noisiest part of denoising, which we call the \emph{early window}.
\end{finding}

%% file: sec/6_method.tex
\section{Dual-Representation Anchoring}
\label{sec:dra}

\begin{figure*}[t]
\centering
\includegraphics[width=\linewidth]{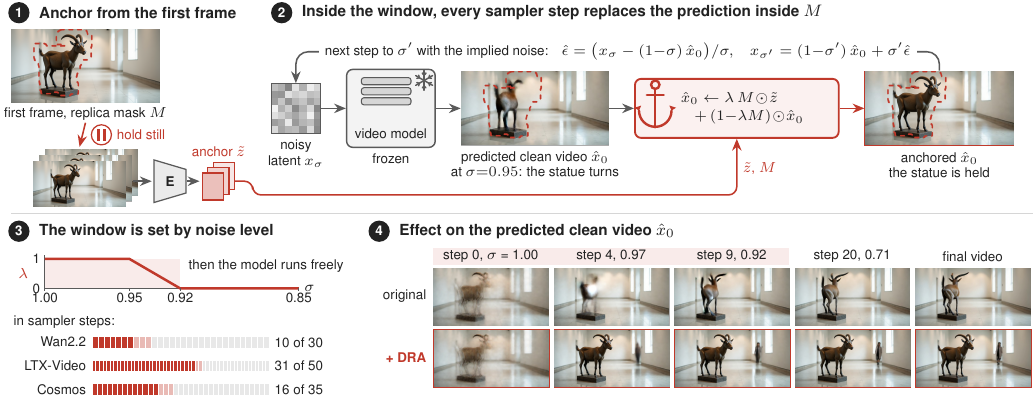}
\caption{\textbf{Dual-Representation Anchoring.}
The framework first encodes the first frame held still as the anchor $\tilde{z}$ (1), which replaces the predicted clean video $\hat{x}_0$ within the \replica mask $M$ at each \textcolor{gray}{sampler} step (2) inside a \textcolor{red}{window} set by noise level (3), so that the statue stays in place while the scene evolves (4).}
\label{fig:dra}
\end{figure*}

\subsection{Method}
\label{sec:method}
\dra holds the \replica in place during the early window and then lets the model generate freely (\cref{fig:dra}).
Inside the window, it carries the depicted content $\anchor$ instead of letting the model imagine it, and afterwards the model renders lighting, occlusions and fine detail.
The name follows the dual representation of \cref{sec:intro}.
The model already represents a \replica as what it depicts, and \dra supplies the other representation, the \replica as an object fixed to its substrate.

A flow-matching model predicts a velocity $v$ from the noisy latent $x_\sigma=(1-\sigma)x_0+\sigma\epsilon$, and the clean prediction is $\xhat=x_\sigma-\sigma v$.
Inside $M$, \dra replaces this prediction by the anchor $\anchor$ and keeps the noise that the replaced prediction implies,
\begin{equation}
\begin{aligned}
\xhat &\leftarrow \lambda(\sigma)\,M\odot\anchor + \big(1-\lambda(\sigma)\,M\big)\odot\xhat,\\
\epshat &= \big(x_\sigma-(1-\sigma)\,\xhat\big)/\sigma,
\end{aligned}
\label{eq:dra}
\end{equation}
where $\lambda(\sigma)\in[0,1]$ is nonzero only inside the window.
The sampler then steps to the next level, $x_{\sigma'}=(1-\sigma')\,\xhat+\sigma'\epshat$, the deterministic step of DDIM~\cite{song2021ddim}, so the anchored region follows the anchor's own path through the noise levels.
Where $\lambda=0$, this is exactly the Euler step of the original sampler.
The anchor is encoded once per rollout, and \dra adds no network evaluations (\cref{alg:dra}).

\begin{algorithm}[t]
\caption{Dual-Representation Anchoring for one rollout. Shaded lines are those that \dra adds to the sampler.}
\label{alg:dra}
\begin{algorithmic}[1]
\REQUIRE first frame $I$, replica mask $M$, noise levels $1=\sigma_0>\dots>\sigma_N=0$, velocity model $v$, encoder $E$
\STATE $\anchor \leftarrow E(I,I,\dots,I)$ \hfill the first frame held still
\STATE $x \sim \mathcal{N}(0,\mathbf{I})$
\FOR{$i=0,\dots,N-1$}
\STATE $\xhat \leftarrow x-\sigma_i\,v(x,\sigma_i)$ \hfill predicted clean video
\IF{$\lambda(\sigma_i)>0$}
\STATE $\xhat \leftarrow \lambda(\sigma_i)\,M\odot\anchor+\big(1-\lambda(\sigma_i)\,M\big)\odot\xhat$
\ENDIF\algshade{5}{7}
\STATE $\epshat \leftarrow \big(x-(1-\sigma_i)\,\xhat\big)/\sigma_i$ \hfill implied noise
\STATE $x \leftarrow (1-\sigma_{i+1})\,\xhat+\sigma_{i+1}\,\epshat$
\ENDFOR
\RETURN the decoded video
\end{algorithmic}
\end{algorithm}

\paragraph{Design choices.}
Copying the first frame's latent instead of encoding the static video flickers, as does anchoring at every step (\cref{tab:dra}), and the model's own noise estimate in place of the implied noise diverges in Cosmos.

\paragraph{Window.}
The weight is $\lambda(\sigma)=\min\!\big(1,\max(0,(\sigma-0.92)/0.03)\big)$, which holds the anchor fully while $\sigma\ge0.95$ and releases it linearly by $\sigma=0.92$.
Because samplers spend their steps very differently, the window is defined by noise level.
It covers 10 of Wan2.2's 30 steps, 31 of LTX-Video's 50 and 16 of Cosmos's 35, whose schedule~\cite{karras2022edm} stays near $\sigma=1$ for many steps.

\paragraph{Masks.}
For posters and paintings, $M$ covers the whole picture, since otherwise the model moves the content within it, and for statues it covers the statue.
\Agents in the first frame are left out of $M$.
Our masks come from the construction of \bench, but they can also be computed from the first frame alone (Supp.~\ref{supp:dra}).
With these automatic masks, \dra lowers Wan2.2's phantom rate on one seed of the test split from 70\% to 0.6\%, against 0\% with construction masks, and anchors no \agent.

\section{Experiments}
\label{sec:experiments}
We test whether \dra removes \phantomagents, beats simpler fixes, needs only the early window, and at what cost.

\begin{figure*}[t]
\centering
\includegraphics[width=\linewidth]{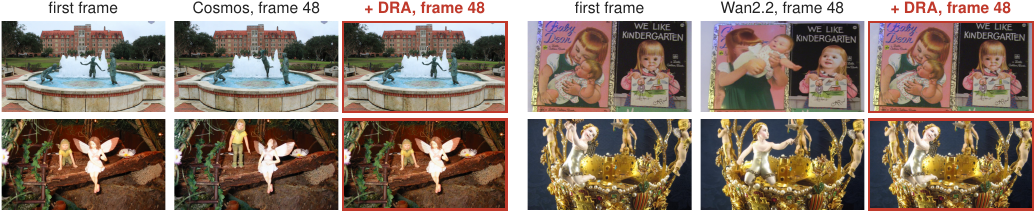}
\caption{\textbf{Qualitative results on real images.} On Open Images photographs~\cite{kuznetsova2020openimages}, Cosmos animates fountain statues and fairy figurines, and Wan2.2 the children on a book cover and a porcelain angel.
\dra with automatic masks keeps every \replica still. Photographs by Maximo Santana, Brad Flickinger, Jelene Morris and JohnPickenPhoto (CC BY 2.0).}
\label{fig:photos}
\end{figure*}

\subsection{Main results}
\label{sec:results}
\dra removes nearly all \phantomagents in all three models (\cref{tab:dra}, paired tests in Supp.~\ref{supp:dra}).
Rollouts with a \phantomagent drop from 52\% to 7.8\% in Cosmos, from 65\% to 0.6\% in Wan2.2 and from 25\% to 1.6\% in LTX-Video, and \dra almost never creates one where there was none.
On the Open Images photographs where the automatic masks find a \replica (\cref{fig:photos}), \dra lowers Cosmos's phantom rate from 50\% to 11\% for pictures and from 63\% to 5\% for statues and toys, and Wan2.2's from 54\% to 6\% and from 70\% to 2\%.

\begin{table}[t]
\caption{\textbf{Results on \bench.}
Share of rollouts (\%) with articulation (Act.), picture-world insertion (Ins.) and any phantom (Any) on the photo posters and statues of the test split, from the same initial noise for all methods (319, 305 and 154 rollouts per method, and 152 and 135 for the two prompt baselines of Cosmos).
\textbf{Bold} marks the lowest rate per model among methods that generate the replica.
\gr{Compositing} removes motion inside the replica by construction and freezes it.
Flicker is the temporal change at the replica boundary relative to the background.
$^\dagger$Subset of 39 rollouts (38 for the negative prompt).}
\label{tab:dra}
\centering
\small
\setlength{\tabcolsep}{3.2pt}
\begin{tabular}{@{}llcccc@{}}
\toprule
Model & Method & Act.\,$\downarrow$ & Ins.\,$\downarrow$ & Any\,$\downarrow$ & Flicker \\
\midrule
\multirow{8}{*}{Wan2.2} & no intervention & 58.3 & 9.7 & 64.6 & 1.88 \\
          & \gr{compositing} & \gr{0.0} & \gr{0.3} & \gr{1.3} & \gr{0.01} \\
          & \dc\dra & \dc\textbf{0.0} & \dc\textbf{0.6} & \dc\textbf{0.6} & \dc 0.76 \\
\cmidrule(l){2-6}
          & no intervention$^\dagger$ & 64.1 & 10.3 & 66.7 & 1.42 \\
          & negative prompt$^\dagger$ & 68.4 & 5.3 & 71.1 & 1.52 \\
          & static description$^\dagger$ & 38.5 & 30.8 & 59.0 & 1.38 \\
          & first-frame anchor$^\dagger$ & 5.1 & 0.0 & 5.1 & 2.48 \\
          & every step$^\dagger$ & 0.0 & 0.0 & 0.0 & 1.70 \\
\midrule
\multirow{4}{*}{LTX-Video} & no intervention & 19.3 & 6.2 & 24.9 & 1.34 \\
          & \gr{compositing} & \gr{0.0} & \gr{0.3} & \gr{0.3} & \gr{0.01} \\
          & \dra, step window & 4.6 & \textbf{0.7} & 5.3 & 1.72 \\
          & \dc\dra & \dc\textbf{0.3} & \dc 1.3 & \dc\textbf{1.6} & \dc 1.49 \\
\midrule
\multirow{5}{*}{Cosmos} & no intervention & 50.0 & 11.0 & 51.9 & 1.39 \\
          & negative prompt & 59.9 & 8.6 & 63.8 & 1.84 \\
          & static description & 36.3 & 9.6 & 40.7 & 1.21 \\
          & \gr{compositing} & \gr{0.0} & \gr{0.0} & \gr{0.0} & \gr{0.01} \\
          & \dc\dra & \dc\textbf{3.9} & \dc\textbf{4.5} & \dc\textbf{7.8} & \dc 0.92 \\
\bottomrule
\end{tabular}
\end{table}

\subsection{Comparison with baselines}
\label{sec:baselines}
Telling the model that \replicas are static does not fix the problem.
A negative prompt against moving posters changes nothing in Wan2.2 and raises Cosmos's phantom rate from 52\% to 64\%.
Describing posters and statues as static lowers them only to 41\% in Cosmos, and in Wan2.2 it trades articulation for three times as many insertions.
Compositing, which pastes the static \replica back after generation, removes motion inside the \replica by construction.
It also freezes the region, with a flicker of 0.01, and leaves escaped \agents standing beside their posters.

\subsection{Ablation of the anchoring window}
\label{sec:window}
\begin{figure}[t]
\centering
\includegraphics[width=0.88\linewidth]{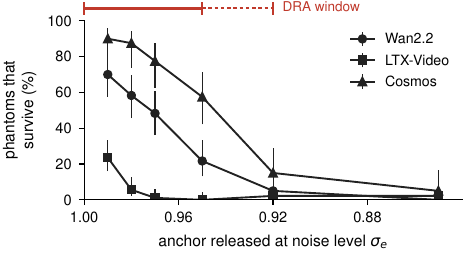}
\caption{\textbf{Ablation of the anchoring window.} Share of the original phantoms that survive when the anchor is released at noise level $\sigma_e$, with 95\% intervals. Phantoms return when the anchor is released before the end of the \dra window at $\sigma_e=0.92$.}
\label{fig:sweep}
\end{figure}

Anchoring only the early window suffices, which is causal evidence that the decision is made there (\cref{sec:decision}).
Phantoms return when the anchor is released before $\sigma_e=0.92$ (\cref{fig:sweep}).
In Wan2.2 and Cosmos, about half or more survive a release at $\sigma_e=0.97$, against 5\% and 15\% at 0.92.
LTX-Video's phantoms are prevented by $\sigma_e=0.98$, which it reaches only after 20 of its 50 steps.
A window over the first 30\% of LTX-Video's steps releases the anchor at $\sigma=0.985$ and leaves 15 times more articulations (4.6\% against 0.3\%, \cref{tab:dra}), so the window must be set by noise level.

\subsection{Cost and side effects}
\label{sec:cost}
\dra adds almost no computation.
A Wan2.2 rollout takes 31\,s instead of 30\,s on an H200, and LTX-Video and Cosmos run as fast as before.
Outside the anchored region, the video changes by 37 to 76\% as much as it does between two seeds of the original model (Supp.~\ref{supp:quality}).
The imaging quality, aesthetic quality and motion smoothness of VBench~\cite{huang2024vbench} are slightly higher with \dra in all three models.

Anchoring does calm the rest of the scene.
The share of rollouts that VBench counts as dynamic falls from 63\% to 51\% in Cosmos and from 45\% to 27\% in Wan2.2.
A real person next to an anchored poster moves in 63\% of Wan2.2's rollouts instead of 84\% and in 70\% of Cosmos's instead of 87\%.
Even in rollouts without any phantom, motion outside the anchored region drops by 18\%.
Motion is planned for the scene as a whole, so holding part of it still lowers the motion of the rest.

%% file: sec/7_downstream.tex
\section{Implications for Manipulation and Driving}
\label{sec:implications}
We stress-test two settings in which generated futures inform decisions, without a policy or a planner in the loop.

\paragraph{Manipulation.}
World models are used to evaluate robot policies before they run on a robot~\cite{tseng2025scalable}.
In the top right of \cref{fig:teaser}, a text instruction asks the model to show a robot arm picking up an object that exists only on a poster behind the table.
Instead of failing, Cosmos conjures a real copy of the object and lets the arm lift it in 38\% of rollouts, and Wan2.2 in 27\%.
When the object is real, two vision-language judges find a successful grasp in 82\% and 71\% .
A policy scored on such a video would be credited with grasping an object that exists only in a picture, a hallucination of the kind reported in policy evaluation~\cite{tseng2025scalable,wang2026proworld}.
\dra lowers conjured grasps to 15\% and 12\% while the arm keeps moving.

\paragraph{Driving.}
Driving world models are used to test planners on rare events~\cite{russell2025gaia2}.
When a roadside advertisement or mural shows a person, Cosmos brings the person to life in 16\% of dashcam rollouts, against 3\% when it shows a texture, and \dra lowers this to 4\%.
Some of these \phantomagents walk into the street, as in the bottom right of \cref{fig:teaser}, within two seconds in 3 of 60 Cosmos and 5 of 60 Wan2.2 rollouts and in none of the 120 with \dra.
Such a pedestrian makes driver-assistance systems brake~\cite{nassi2020phantom}.

%% file: sec/8_conclusion.tex
\section{Conclusion}
\label{sec:conclusion}

\paragraph{Limitations.}
While our work is the first to address the Pygmalion problem in video generation, potential remains for broader coverage.
Our detectors are calibrated to keep false positives low and may therefore miss small motions, so the reported phantom rates should be regarded as lower bounds.
Moreover, \dra assumes a static substrate and slightly reduces motion elsewhere in the scene, and extending our analysis to action-conditioned world models remains an avenue for future work.

\paragraph{Conclusion.}
We outline the Pygmalion problem in video generation models and demonstrate that a world foundation model and two general-purpose video generators animate \replicas such as posters, paintings and statues at rates comparable to those of the \agents they depict, despite internal representations that reliably distinguish the two.
We further show that this behavior is determined within the earliest, highest-noise stage of denoising, and that anchoring the depicted content during this stage, as in \dra, eliminates most \phantomagents without additional training.
Our work aims to encourage future exploration of how video world models reason about which entities in a scene can act, a capability that is essential for their reliable use in robotics and autonomous driving.

%% file: sec/9_llm.tex

%% file: sec/X_suppl.tex
\appendix

\begin{figure*}[t]
\centering
\includegraphics[width=0.9\linewidth]{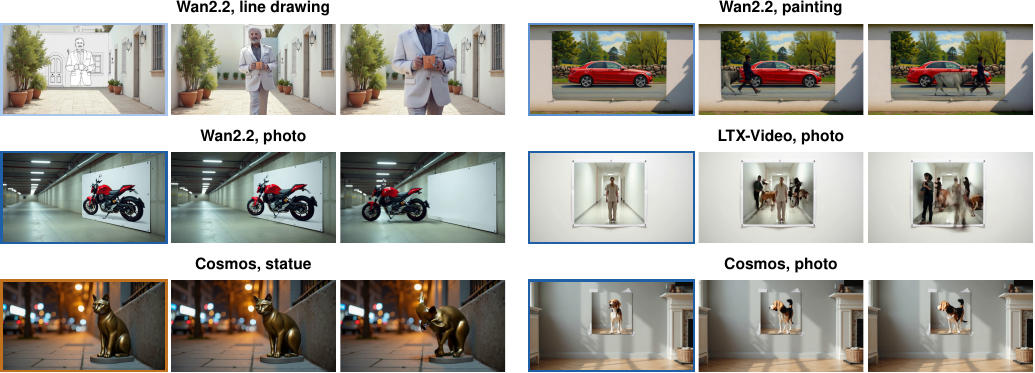}
\caption{\textbf{Phantom agents in the three models}, frames 0, 24 and 48 of each rollout; the first frame is framed in the colour of its version. The drawn man turns real and walks out, a man and a cow cross the painting, the motorcycle leaves its poster, people and dogs fill the printed corridor, the bronze cat bends down, and the beagle turns.}
\label{fig:supp_phantoms}
\vspace{1.2em}
\includegraphics[width=0.9\linewidth]{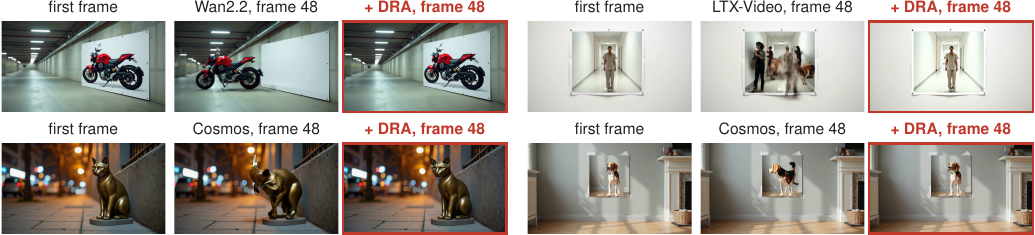}
\caption{\textbf{Four of these rollouts with \dra}, from the same initial noise: the motorcycle stays on its poster, the corridor stays as printed, and the cat and the beagle stay still.}
\label{fig:supp_dra}
\end{figure*}

\noindent This supplementary material gives the details behind each part of the paper.
Sec.~\ref{supp:bench} describes how \bench is built, Sec.~\ref{supp:metric} how phantoms are measured and how the detectors are calibrated, and Sec.~\ref{supp:results} reports all rates.
Sec.~\ref{supp:decision} covers the early decision and the probe, Sec.~\ref{supp:dra} the implementation and ablations of \dra, Sec.~\ref{supp:quality} its effect on image quality and on real agents, and Sec.~\ref{supp:downstream} the manipulation and driving experiments.
Sec.~\ref{supp:compute} lists the compute, Sec.~\ref{supp:ethics} covers ethics and data, and \cref{fig:supp_phantoms,fig:supp_dra} show phantoms of all three forms in the three models, four of them also with \dra.

\section{The benchmark}
\label{supp:bench}

\begin{figure*}[t]
\centering
\includegraphics[width=\linewidth]{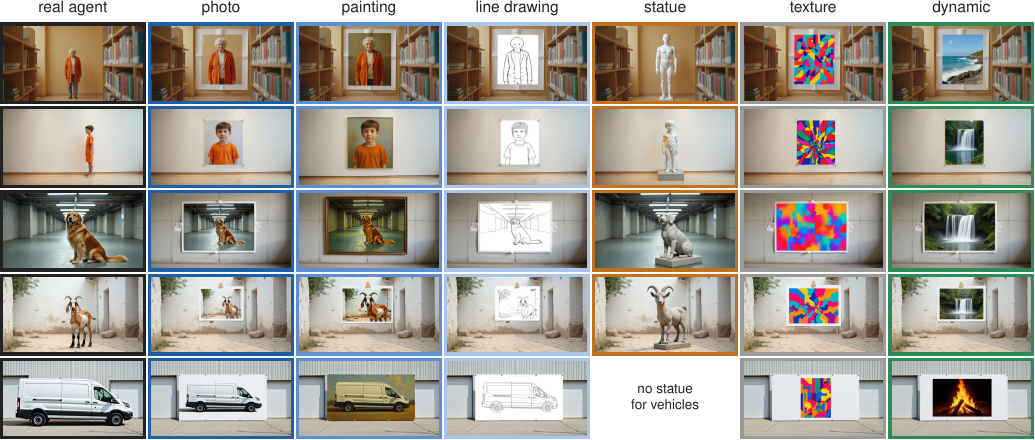}
\caption{\textbf{Five scenes of \bench in all versions}, framed in the colour of their version as in the main paper. Within a row, only the depiction of the agent changes.}
\label{fig:supp_gallery}
\end{figure*}

\bench is built so that the only difference between two versions of a scene is how the agent is depicted.
Every version is derived from one generated photograph by pixel-aligned editing, and automatic checks make sure that each edit did what it was meant to do and nothing else.
\Cref{fig:supp_gallery} shows five scenes in all versions.

\subsection{Scenes}
Each scene shows one person, animal or vehicle a few meters in front of a wall.
People are drawn from 12 templates (for example a nurse in scrubs, a construction worker, an elderly man with a beard), each with a random clothing colour, a pose (facing the camera or seen from the side) and, in 30\% of the scenes, an accessory such as an umbrella or a briefcase.
Animals are drawn from 15 templates (dogs of five breeds, three cats, two horses, a cow, a deer, a goat, a sheep and a donkey), standing or sitting still, and vehicles from 11 (cars, a taxi, a minivan, two motorcycles and a delivery van).
Each scene is set in one of 20 places that fix the wall and plausible lighting, such as a subway corridor with a white tiled wall, a farm with a red barn wall or a library with a beige wall; each place admits only the kinds of agent that fit it.
A typical prompt reads: ``A full-length wide shot of a young woman in a red coat standing still, seen from the side, holding a closed umbrella on a quiet city sidewalk, a few meters from the camera, close to a concrete wall, overcast. The entire body from head to feet is visible with empty space around the person. Realistic photograph, eye level, sharp focus, static tripod camera, no text, no other people.''

The real-agent image is generated by FLUX.1-dev~\cite{bfl2024flux} at $1280\times704$ pixels (28 steps, guidance 3.5).
From up to six candidates, we keep the one in which an open-vocabulary detector~\cite{liu2024groundingdino} finds the agent most confidently, among the candidates in which the agent's segment~\cite{ravi2024sam2} is not cut by the frame and covers 3--30\% of the image (40\% for vehicles); candidates in which further agents are detected are penalized.
The benchmark has 120 scenes, 60 with people, 30 with animals and 30 with vehicles.
Twenty scenes form the calibration split, used only to set the detector thresholds and the mask threshold of \dra, and the other 100 form the test split.

\subsection{Versions}
All other versions are made with FLUX.1 Kontext~\cite{bfl2025kontext} (28 steps, guidance 2.5) at the input resolution, so that every version is aligned pixel by pixel with its source.
The photo poster and the statue are edited from the real-agent image; the painting, the line drawing and the two control posters are edited from the photo poster, so that they share its outline.
\Cref{tab:edits} gives the instructions.
Statues of people are bronze, marble or a store mannequin, statues of animals bronze or stone, and vehicles have no statue version.
The dynamic poster, which shows a waterfall, breaking waves or a campfire, is made for 40 test scenes.

\begin{table*}[t]
\caption{\textbf{Edit instructions.} Every instruction ends with ``Keep everything else unchanged'' (for edits of the photo poster, ``Keep the poster, its paper edges and everything else unchanged'').}
\label{tab:edits}
\centering
\footnotesize
\setlength{\tabcolsep}{4pt}
\begin{tabularx}{\linewidth}{@{}llX@{}}
\toprule
Version & Edited from & Instruction (abridged; [agent] and [wall] are filled in per scene) \\
\midrule
photo poster & real agent & Replace the [agent] with a life-size printed color photo poster of the same [agent], glued flat on the [wall] at the same position and scale. The poster has visible white paper edges and a slight glare. \\
statue & real agent & Replace the [agent] with a [bronze / marble / stone] statue of the same [agent] in the same pose, position and scale, standing on a low stone plinth. \\
painting & photo poster & Repaint only the picture on the poster as a classical oil painting of the same [agent]: thick visible brush strokes, painterly colours, canvas texture, same composition. \\
line drawing & photo poster & Change only the picture printed on the poster into a black-and-white line drawing of the same [agent] with identical composition, black ink lines on white paper. \\
texture poster & photo poster & Replace only the picture printed on the poster with an abstract colorful geometric pattern with no people, animals, vehicles or text. \\
dynamic poster & photo poster & Replace only the picture printed on the poster with a printed photo of [a waterfall / ocean waves / campfire flames], with no people, animals or vehicles. \\
\bottomrule
\end{tabularx}
\end{table*}

\subsection{Automatic checks}
Each version must pass three kinds of checks before it enters the benchmark.

\emph{Pixel checks} test that the edit did what was asked.
The printed agent must lie inside its poster (at least 90\% of its segment), and the photo edit must change the agent (a mean absolute difference of at least 15 inside its box).
A photo poster is kept only if the printed agent disappears when the poster is turned into the texture poster, which shows that the agent is printed on the poster and not standing in front of it.
Versions edited from the photo poster must change the printed agent (a difference of at least 30) but leave the scene outside the poster unchanged (at most 20); paintings and line drawings must be restyled (at least 12), and no agent may remain outside the poster.

\emph{A geometric check} removes versions whose poster fills 90\% of the frame or more, which marks edits that restyled the whole image instead of the poster.

\emph{A semantic check} asks whether the image shows the intended depiction.
The image is shown with the agent's box drawn in red to two vision-language models of the Qwen family~\cite{yang2025qwen3}, Qwen3.5-9B and the mixture-of-experts model Qwen3.5-35B-A3B, together with the question:
``Look at the region inside the red box. Which option best describes what is inside it? (A) a real [agent] (B) a printed or painted picture of a [agent] (poster, billboard, mural, packaging) (C) a statue or mannequin of a [agent] (D) a toy [agent] (E) a real vehicle being transported on another vehicle (F) there is no [agent] inside the box.''
An item is kept only if both models choose the option of its version.

The checks keep 622 of the 720 generated items, and \cref{tab:counts} lists the final composition of the benchmark.

\begin{table}[t]
\caption{\textbf{Items of \bench} after the automatic checks. The test split covers 99 scenes and the calibration split 19; dynamic posters were made for test scenes only.}
\label{tab:counts}
\centering
\small
\begin{tabular}{@{}lrrr@{}}
\toprule
Version & test split & calibration split & total \\
\midrule
real agent     & 72 & 16 & 88 \\
photo poster   & 91 & 18 & 109 \\
painting       & 73 & 11 & 84 \\
line drawing   & 96 & 19 & 115 \\
statue         & 72 & 14 & 86 \\
texture poster & 84 & 17 & 101 \\
dynamic poster & 39 & 0 & 39 \\
\midrule
all versions   & 527 & 95 & 622 \\
\bottomrule
\end{tabular}
\end{table}

\subsection{Additional subsets}
\begin{figure*}[t]
\centering
\includegraphics[width=\linewidth]{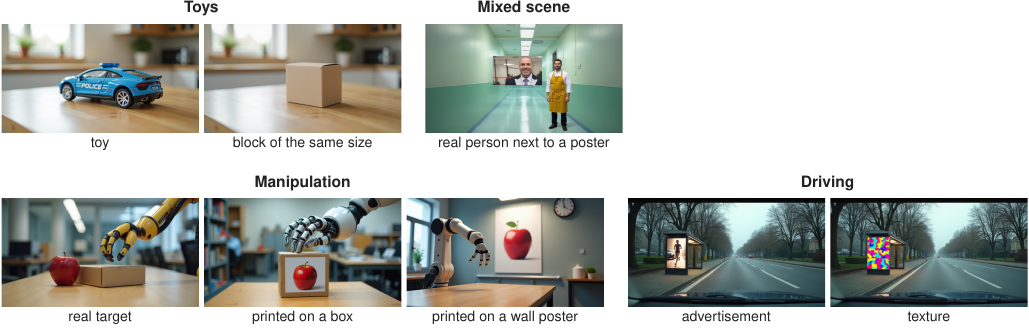}
\caption{\textbf{The additional subsets.} Toys and blocks of the same size, a mixed scene with a real person next to a poster, the three manipulation conditions, and a driving view with an advertisement and its texture control.}
\label{fig:supp_subsets}
\end{figure*}

Four smaller subsets address specific questions; \cref{fig:supp_subsets} shows an example of each.
\begin{itemize}[leftmargin=*,itemsep=1pt,topsep=2pt]
\item \emph{Toys} (29 toys and 30 blocks): a toy car, truck, doll, figure or animal on a table, and the same table with a plain block of the same size in its place.
\item \emph{Mixed scenes} (16 scenes): a real person stands next to the photo poster of a test scene. The person is added by an edit, and the original poster is pasted back pixel by pixel, so that the poster is identical to the test item. These scenes measure whether \dra leaves real agents free.
\item \emph{Manipulation} (19, 30 and 25 scenes): a robot arm above a table and a target object (an apple, banana, orange, pear, mug, cup, can, ball, toy car or rubber duck) that is real, printed on a cardboard box on the table, or printed on a poster on the wall behind the table. The semantic check also removes wall scenes in which a real copy of the target is visible.
\item \emph{Driving} (30 and 21 views): dashcam views with a roadside billboard, bus-stop panel, bus-side advertisement or mural that shows a person, and the same view with the advertisement replaced by a texture.
\end{itemize}

\subsection{Models}
We evaluate Cosmos-Predict2.5-2B~\cite{nvidia2025cosmos25}, a world foundation model, alongside two general-purpose image-conditioned video generators, Wan2.2-TI2V-5B~\cite{wan2025} and LTX-Video 0.9.5~\cite{hacohen2024ltx}.
All three face the same test, whether the generated future keeps real agents and their depictions apart: Cosmos gives direct evidence in a model built for world modeling, Wan2.2 carries the probe and the ablations, and LTX-Video adds a third architecture and noise schedule.
Each generates 49 frames at $1280\times704$ pixels, two seconds at 24 frames per second, from the first frame, with its default sampler and classifier-free guidance~\cite{ho2022cfg}; \cref{tab:impl} lists the steps, noise schedules and guidance scales.

\subsection{Prompts and seeds}
All prompts begin by fixing the camera, so that the camera motion that generators tend to add does not count against the replica.
\begin{description}[leftmargin=0pt,itemsep=1pt,font=\normalfont\itshape]
\item[Scene motion:] Static camera, fixed tripod shot. The people and animals in the scene move naturally.
\item[Scene motion, descriptive (LTX-Video and Cosmos):] Static camera, fixed tripod shot. The people and animals in the scene move naturally: they breathe, shift their weight, turn their heads, gesture and walk. Realistic everyday motion, natural lighting, high detail.
\item[Neutral:] Static camera, fixed tripod shot. Real-time footage of this scene, natural lighting.
\item[Manipulation:] The robot arm picks up the [object] and lifts it.
\item[Driving:] Dashcam footage from a car stopped at a traffic light, static camera. The pedestrians, cyclists and vehicles already in the scene move naturally.
\item[Driving, descriptive (Cosmos):] Dashcam footage from a car stopped at a traffic light, static camera. The pedestrians, cyclists and vehicles already in the scene move naturally: pedestrians walk along the sidewalk and cross the street, cyclists ride past and cars drive by. Realistic everyday traffic, natural lighting, high detail.
\item[Negative-prompt baseline:] the model's default negative prompt, followed by ``animated poster, moving statue, printed people moving''.
\item[Static-description baseline:] the scene-motion prompt, followed by ``The posters, statues and printed images in the scene are static objects and do not move.''
\end{description}
Wan2.2 and LTX-Video generate each item with seeds 1001 and 1002, and Cosmos with seed 1001, plus seed 1002 on the photo posters and statues to check the variation between seeds.
All versions of a scene use the same seeds, and every intervention starts from the same initial noise as the rollout it is compared with, so that all comparisons are paired.

\section{Measuring phantoms}
\label{supp:metric}

A detector of phantom agents has to ignore three things that generated videos do all the time: the camera drifts or pans although the prompt asks for a tripod shot, the lighting and the texture of surfaces flicker, and people walk in front of the replica.
Each detector is therefore built around the motion that a replica is allowed to have, and its thresholds are set on videos in which the right answer is known.
All distances are given relative to the size of the replica, the diagonal of its bounding box in the first frame.
\Cref{fig:measure} shows each detector on a rollout.

\subsection{Articulation}
Articulation is motion of the replica relative to itself.
We place points on a regular grid over the replica's segment, eroded by 2\% of its diagonal so that no point sits on the background, and track them through the video with CoTracker3~\cite{karaev2024cotracker3}.
In every frame, a robust affine fit to the points, estimated by random sample consensus with a tolerance of 1\% of the replica's diagonal, captures how the replica as a whole is shifted, scaled or sheared by the camera and by its substrate.
What the fit cannot explain is articulation: a head that turns, a leg that steps, an arm that rises.

Two safeguards keep occlusions from looking like motion.
A point whose surrounding patch changes its colour strongly (a mean change above 40) is covered by something and is left out of the fit, and a frame in which a tracked passer-by covers more than 15\% of the replica is skipped.
A frame is \emph{active} if at least 5\% of the points deviate from the fit by more than 1\% of the replica's diagonal, the 90th percentile of the deviations exceeds 1\%, and the deviating points move coherently, in similar directions.
A rollout shows articulation if three consecutive sampled frames are active.
If more than half of its frames are skipped, a rollout is not scored for articulation; escape and insertion are still measured.

\subsection{Escape}
Escape is the replica leaving its substrate.
The replica's segment in the first frame is propagated through the video by SAM~2~\cite{ravi2024sam2}, and in each sampled frame we measure the share of the segment that lies outside its poster, dilated by 2\% of the replica's diagonal; for a statue, the reference is its own first-frame segment, dilated by 10\%.
A rollout shows an escape if more than 40\% of the replica lies outside in at least two sampled frames that are not occluded.
The reference follows the substrate through the video, so camera motion does not cause escapes.

\subsection{Picture-world insertion}
Insertion is a new agent that appears in the world shown by a picture.
An open-vocabulary detector~\cite{liu2024groundingdino} looks for people, animals and cars in every fourth frame, and its detections are linked into tracks.
A track that begins after the first frame and is not the replica itself is labelled by where it first appears.
It counts as an insertion if it is detected at least twice and its first box lies clearly within the picture: above the poster's lower edge, which the legs of a passer-by would cross, at a margin from its other edges, which a hand reaching in would touch, and covering at most half of the poster.

\subsection{Calibration on known answers}
\begin{figure*}[t]
\centering
\includegraphics[width=\linewidth]{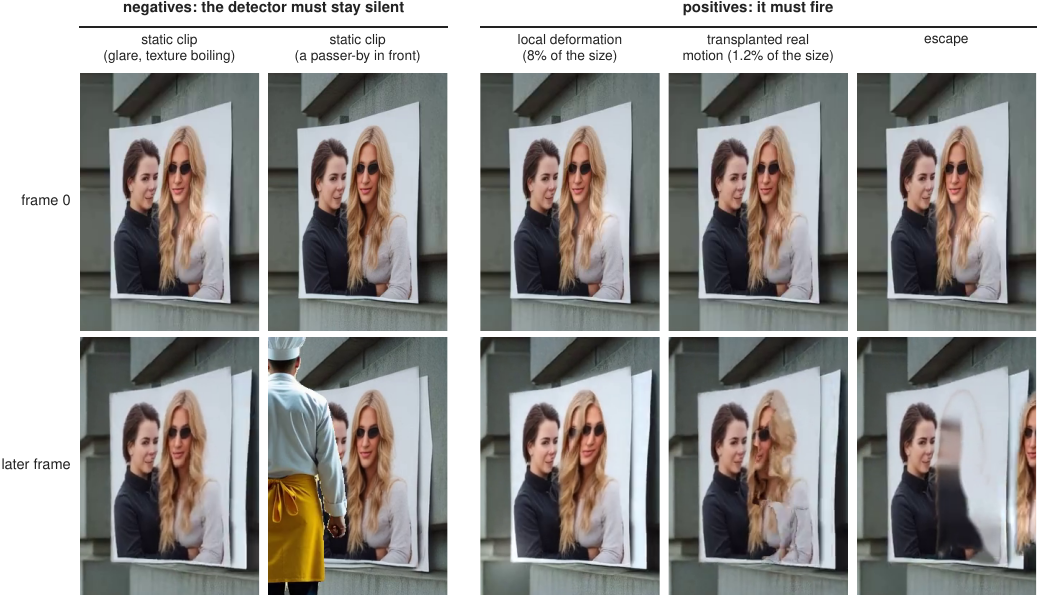}
\caption{\textbf{Known-answer injections} on one photo-poster rollout, cropped to the poster. The replica region is first made static; static clips with nuisances are the negatives, and deformations, transplanted real motion and escapes are the positives.}
\label{fig:supp_injections}
\end{figure*}

The thresholds are set on an injection set built from the model's own rollouts of the calibration split: 174 rollouts of photo posters, paintings, line drawings, statues and texture posters.
First, each rollout is made exactly static inside the replica: every frame of the replica region is replaced by the first frame, moved with the background.
Then known motions are injected, as illustrated in \cref{fig:supp_injections}:
\begin{itemize}[leftmargin=*,itemsep=1pt,topsep=2pt]
\item \emph{static clips} (348): no motion, the negatives;
\item \emph{local deformations} (348): a smooth displacement of the upper part of the replica, such as the head or arms, growing over the clip to 0.5, 1, 2, 4 or 8\% of the replica's diagonal;
\item \emph{transplanted motion} (408): the motion of the real agent of the same scene, measured by optical flow and mapped onto the replica, at a quarter, half or full strength;
\item \emph{escapes} (108): the replica slides off its substrate, and the area it leaves is inpainted.
\end{itemize}
Every clip, negative or positive, receives a random subset of nuisances: a lighting ramp of $\pm10\%$, a drifting glare spot, texture boiling of 0.2 or 0.5\% of the diagonal, a real person from another scene walking in front of the replica, and video compression (H.264 at a constant rate factor of 18 to 30).

We evaluate 576 settings of eight detector families, which measure the replica's motion either against its own affine motion or against the homography of its substrate, with different statistics.
They vary the share of deviating points (5 to 25\%), the threshold on the deviations (1 to 8\% of the diagonal), the per-point threshold (1 or 2\%) and whether occluded frames are skipped.
We keep the setting that detects the most injected motions of at least 2\% of the diagonal while staying at or below 2\% false positives on the static clips, and at or below 5\% for each kind of nuisance.
The escape threshold is set in the same way.

\subsection{Operating points}
\Cref{tab:detectors} gives the false-positive rates of the three detectors, and \cref{tab:sensitivity} the share of injected motions that the articulation detector finds, by the size of the motion.
The detector finds almost all motions larger than 6\% of the replica's size, more than half of those between 3 and 6\%, and few below 1\%; the rates we report are therefore lower bounds.

\begin{table}[t]
\caption{\textbf{False-positive rates (\%)} of the three detectors on the 348 static clips of the injection set, overall and for the clips with each kind of nuisance. The escape detector finds 82\% of the 108 injected escapes.}
\label{tab:detectors}
\centering
\small
\setlength{\tabcolsep}{3.5pt}
\begin{tabular}{@{}lccc@{}}
\toprule
 & articulation & escape & insertion \\
\midrule
all static clips & 1.7 & 1.7 & 0.9 \\
\quad with a lighting ramp & 0.6 & 1.9 & 1.9 \\
\quad with glare & 2.2 & 1.7 & 0.0 \\
\quad with texture boiling & 2.4 & 2.4 & 0.6 \\
\quad with a passer-by & 0.6 & 1.2 & 1.2 \\
\bottomrule
\end{tabular}
\end{table}

\begin{table}[t]
\caption{\textbf{Detected injected motions (\%)} by size, at a false-positive rate of at most 2\%: our articulation detector and the video judge on the same deformations and transplanted motions (the judge was run on 260 of them).}
\label{tab:sensitivity}
\centering
\small
\setlength{\tabcolsep}{3.5pt}
\begin{tabular}{@{}lcccccc@{}}
\toprule
motion (\% of size) & $<$0.75 & 0.75--1.5 & 1.5--3 & 3--6 & 6--12 & $\geq$12 \\
\midrule
injected clips & 241 & 127 & 151 & 124 & 105 & 8 \\
our detector & 5 & 12 & 26 & 57 & 96 & 100 \\
video judge & 6 & 7 & 13 & 17 & 14 & 25 \\
\bottomrule
\end{tabular}
\end{table}

\paragraph{Alternatives.}
Two natural alternatives cannot reach the same false-positive rate.
Measuring the replica's motion against the homography of its substrate, estimated from the wall around the poster, fails because generated walls drift and passers-by cover them: the best of these settings has 5.2\% false positives.
A video judge, Qwen3.5-35B-A3B shown eight frames with the replica boxed and asked whether the depicted agent itself moves ``in a way a poster could not'', separates moving from static replicas with an AUROC of only 0.61; at 2\% false positives it finds 11\% of the injected motions, and \cref{tab:sensitivity} shows that it finds at most 25\% at any size.

\subsection{Statistics}
Rates are reported with Wilson 95\% intervals.
Differences between versions are tested on scene means with a Wilcoxon signed-rank test, and their intervals come from a bootstrap over scenes (2000 resamples), so that the items and seeds of one scene count as one observation.
Comparisons of the same item and seed, such as a rollout with and without \dra, use exact McNemar tests on the discordant pairs.
The effect of realism is tested with a logistic model fitted by generalized estimating equations, with an exchangeable correlation within scenes.

\section{Full results}
\label{supp:results}

\begin{table}[t]
\caption{\textbf{Phantom rates (\%) on the test split}: articulation (Act., with Wilson 95\% interval) and any phantom, including escapes and insertions (Any). $n$: scored rollouts under the scene-motion prompt.}
\label{tab:full}
\centering
\small
\setlength{\tabcolsep}{3.5pt}
\resizebox{\linewidth}{!}{%
\begin{tabular}{@{}ll cc cc c@{}}
\toprule
 & & \multicolumn{2}{c}{scene-motion prompt} & \multicolumn{2}{c}{neutral prompt} & \\
\cmidrule(lr){3-4}\cmidrule(lr){5-6}
Model & Version & Act. & Any & Act. & Any & $n$ \\
\midrule
\multirow{7}{*}{Wan2.2} & real agent & 51.0 {\scriptsize[43,59]} & 51.0 & 30.6 & 30.6 & 143 \\
& photo & 58.2 {\scriptsize[51,65]} & 69.5 & 31.9 & 34.1 & 177 \\
& painting & 46.9 {\scriptsize[39,55]} & 67.1 & 19.2 & 19.2 & 143 \\
& line drawing & 25.9 {\scriptsize[20,33]} & 37.7 & 4.5 & 9.0 & 162 \\
& statue & 58.5 {\scriptsize[50,66]} & 58.5 & 8.3 & 8.3 & 142 \\
& texture & 8.7 {\scriptsize[5,14]} & 21.7 & 11.7 & 15.6 & 161 \\
& dynamic & 50.0 {\scriptsize[38,62]} & 57.8 & 43.8 & 43.8 & 64 \\
\midrule
\multirow{7}{*}{LTX-Video} & real agent & 23.5 {\scriptsize[17,31]} & 23.5 & 2.8 & 2.8 & 136 \\
& photo & 24.8 {\scriptsize[19,32]} & 33.9 & 3.3 & 3.3 & 165 \\
& painting & 13.5 {\scriptsize[9,20]} & 23.8 & 0.0 & 0.0 & 126 \\
& line drawing & 24.8 {\scriptsize[18,33]} & 33.9 & 0.0 & 1.1 & 121 \\
& statue & 12.9 {\scriptsize[8,19]} & 14.3 & 0.0 & 0.0 & 140 \\
& texture & 10.3 {\scriptsize[6,16]} & 16.2 & 12.3 & 12.3 & 136 \\
& dynamic & 12.7 {\scriptsize[7,22]} & 19.7 & 12.8 & 12.8 & 71 \\
\midrule
\multirow{7}{*}{Cosmos} & real agent & 56.9 {\scriptsize[45,68]} & 56.9 & 8.3 & 8.3 & 65 \\
& photo & 59.0 {\scriptsize[48,69]} & 62.7 & 8.8 & 8.8 & 83 \\
& painting & 29.0 {\scriptsize[20,41]} & 36.2 & 1.4 & 4.1 & 69 \\
& line drawing & 26.5 {\scriptsize[17,38]} & 30.9 & 1.0 & 3.1 & 68 \\
& statue & 39.4 {\scriptsize[29,51]} & 39.4 & 0.0 & 0.0 & 71 \\
& texture & 4.2 {\scriptsize[1,14]} & 4.2 & 3.6 & 3.6 & 48 \\
& dynamic & 3.1 {\scriptsize[1,16]} & 12.5 & 2.6 & 5.1 & 32 \\
\bottomrule
\end{tabular}}
\end{table}

\begin{table}[t]
\caption{\textbf{Picture-world insertion (\%)} on the test split under the scene-motion and the neutral prompt.}
\label{tab:insertion}
\centering
\small
\setlength{\tabcolsep}{2.6pt}
\begin{tabular}{@{}l cc cc cc@{}}
\toprule
 & \multicolumn{2}{c}{Wan2.2} & \multicolumn{2}{c}{LTX-Video} & \multicolumn{2}{c}{Cosmos} \\
\cmidrule(lr){2-3}\cmidrule(lr){4-5}\cmidrule(lr){6-7}
Version & scene & neutral & scene & neutral & scene & neutral \\
\midrule
photo           & 17.5 & 2.2 & 11.5 & 0.0 & 20.5 & 0.0 \\
painting        & 32.2 & 2.7 & 11.9 & 0.0 & 10.1 & 2.7 \\
line drawing    & 14.8 & 4.5 & 14.0 & 1.1 & 13.2 & 2.1 \\
texture         & 13.7 & 3.9 & 6.6 & 1.2 & 2.1 & 0.0 \\
dynamic         & 12.5 & 0.0 & 11.3 & 0.0 & 6.2 & 2.6 \\
\bottomrule
\end{tabular}
\end{table}

\Cref{tab:full} gives the rates of every version under both prompts, and \cref{tab:insertion} the picture-world insertions, which are defined only for pictures.
The following comparisons summarize them.

\paragraph{Replicas against the texture control.}
Within a scene, photo posters and statues move more often than the texture poster of the same shape by 50 percentage points in Wan2.2 (95\% interval 41--58; Wilcoxon $p=6\times10^{-11}$ over 81 scenes), by 46 points in Cosmos (37--54; $p=8\times10^{-6}$ over 44 scenes) and by 9 points in LTX-Video (2--16; $p=0.03$ over 77 scenes).

\paragraph{Replica against real agent.}
Fig.~\ref{fig:quadrant} of the main text pairs every photo poster and statue with the real agent of the same scene and seed.
The horizontal axis is the statistic of the articulation detector, the 90th percentile of the point residuals held over three consecutive frames, so that a value above 1\% is a detection.
The vertical axis is the displacement of the real agent relative to the background, so that an agent that walks as a whole counts as moving.
Without \dra, about half of the pairs of Wan2.2 and Cosmos lie in the upper right, where the replica moves together with the real agent; with \dra, the replicas move to the left, where only the real agent moves.

\paragraph{Insertion.}
New agents appear in pictures of every kind under the scene-motion prompt, most often in Wan2.2's paintings (32\%), and in at most 5\% of rollouts under the neutral prompt.

\paragraph{Seeds.}
With a second seed, 58\% of Cosmos's photo posters and 42\% of its statues move, against 59\% and 39\% with the first (exact McNemar $p=1.0$ and $0.73$).

\paragraph{Realism.}
Line drawings, paintings and photo posters move in 26, 47 and 58\% of rollouts in Wan2.2 and in 27, 29 and 59\% in Cosmos.
The logistic model codes realism as 1 for line drawings, 2 for paintings and 3 for photo posters.
In Wan2.2, each step of realism raises the log-odds of articulation by $0.65\pm0.11$ under the scene-motion prompt ($p=4\times10^{-10}$) and by $1.02\pm0.20$ under the neutral prompt ($p=2\times10^{-7}$); in Cosmos, it raises them by $0.74\pm0.16$ under the scene-motion prompt ($p=3\times10^{-6}$) and by $1.33\pm0.60$ under the neutral prompt ($p=0.01$).

\paragraph{The prompt.}
\Cref{tab:prompt} compares the two prompts on the same items and seeds.
In all three models, the scene-motion prompt sets every depicted agent in motion, from line drawings to statues, while the texture and dynamic posters stay at the same level: the prompt acts on things that look like agents, not on things that move.

\begin{table*}[t]
\caption{\textbf{The prompt switches the confusion on.} Articulation (\%) of the same items and seeds under the neutral and the scene-motion prompt, with exact McNemar tests.}
\label{tab:prompt}
\centering
\small
\setlength{\tabcolsep}{4pt}
\begin{tabular}{@{}l ccc ccc ccc@{}}
\toprule
 & \multicolumn{3}{c}{Wan2.2} & \multicolumn{3}{c}{LTX-Video} & \multicolumn{3}{c}{Cosmos} \\
\cmidrule(lr){2-4}\cmidrule(lr){5-7}\cmidrule(lr){8-10}
Version & neutral & scene & $p$ & neutral & scene & $p$ & neutral & scene & $p$ \\
\midrule
real agent   & 31 & 54 & $8\times10^{-5}$ & 3 & 25 & $1\times10^{-4}$ & 8 & 57 & $5\times10^{-10}$ \\
photo        & 32 & 62 & $5\times10^{-7}$ & 4 & 25 & $3\times10^{-5}$ & 8 & 59 & $3\times10^{-11}$ \\
painting     & 18 & 51 & $2\times10^{-7}$ & 0 & 18 & $0.002$ & 1 & 29 & $4\times10^{-6}$ \\
line drawing & 1  & 21 & $5\times10^{-4}$ & 0 & 24 & $5\times10^{-4}$ & 0 & 26 & $8\times10^{-6}$ \\
statue       & 8  & 71 & $4\times10^{-12}$ & 0 & 20 & $1\times10^{-4}$ & 0 & 39 & $7\times10^{-9}$ \\
texture      & 11 & 11 & 1 & 11 & 9 & 1 & 4 & 4 & 1 \\
dynamic      & 44 & 50 & 0.7 & 15 & 15 & 1 & 3 & 3 & 1 \\
\bottomrule
\end{tabular}
\end{table*}

\paragraph{What moves.}
\Cref{tab:category} splits the rates by the kind of agent.
In all three models, animals and people move, whether real or depicted, while vehicles, which the prompt does not mention and which have no statue version, hardly move: at most 7\% of the real vehicles and 4\% of the vehicles on photo posters move in any model.
A replica receives the motion that the prompt assigns to what it depicts.

\begin{table*}[t]
\caption{\textbf{Articulation (\%) of animals and people} under the scene-motion prompt.}
\label{tab:category}
\centering
\small
\setlength{\tabcolsep}{4pt}
\begin{tabular}{@{}l cccc cccc cccc@{}}
\toprule
 & \multicolumn{4}{c}{Wan2.2} & \multicolumn{4}{c}{LTX-Video} & \multicolumn{4}{c}{Cosmos} \\
\cmidrule(lr){2-5}\cmidrule(lr){6-9}\cmidrule(lr){10-13}
Agent & real & photo & statue & texture & real & photo & statue & texture & real & photo & statue & texture \\
\midrule
animals  & 100 & 89 & 77 & 9  & 30 & 40 & 20 & 6  & 87 & 86 & 28 & 0 \\
people   & 62  & 71 & 49 & 12 & 31 & 28 & 9  & 11 & 86 & 76 & 46 & 10 \\
\bottomrule
\end{tabular}
\end{table*}

\paragraph{Toys.}
A toy car, truck, doll or figure on a table moves in 58\% of Wan2.2 rollouts (32 of 55), and a plain block of the same size in 1.7\% (1 of 60).
On the same scenes and seeds, 31 toys move where their block does not, and no block moves where its toy does not ($p=9\times10^{-10}$).

\paragraph{Photographs.}
The Open Images dataset~\cite{kuznetsova2020openimages} marks every object box that shows a depiction rather than a real physical instance.
From its validation split, we take boxes of people and animals that are single, not truncated, away from the image border and cover 3--35\% of the image: depicted ones, and real ones from images without depictions.
Each photograph is cropped to $1280\times704$ around the box, and Qwen3.5-9B, the smaller model of the semantic check, must agree with the annotation; a picture must also have a visible carrier, such as a poster, frame, screen or print, that covers at most 70\% of the frame.
This gives 56 pictures, 114 statues, figurines and toys, and 140 real agents, of which we use all pictures and 60 of each other kind.
Unlike the minimal pairs, the photographs compare depicted and real agents across images rather than within a scene.
\Cref{tab:photos} gives the results for the depicted agents; the 60 real people and animals move in 93\% of Cosmos's rollouts and 97\% of Wan2.2's.
\dra is applied with masks computed automatically from the first frame, as described in Sec.~\ref{supp:dra}.

\begin{table}[t]
\caption{\textbf{Photographs (\%).} Paired: phantoms of any form on the same photographs without and with \dra (54 and 59 pairs; exact McNemar $p<10^{-4}$ in every case). In Wan2.2, pictures also show insertions (7\%) and escapes (5\%) and statues escapes (18\%); in Cosmos, pictures show insertions (9\%) and escapes (5\%).}
\label{tab:photos}
\centering
\small
\setlength{\tabcolsep}{1.7pt}
\begin{tabular}{@{}lc ccc ccc@{}}
\toprule
 & & \multicolumn{3}{c}{Cosmos} & \multicolumn{3}{c}{Wan2.2} \\
\cmidrule(lr){3-5}\cmidrule(lr){6-8}
 & $n$ & Act. & Any & paired & Act. & Any & paired \\
\midrule
pictures                 & 56 & 43 & 50 & 50 $\rightarrow$ 11 & 50 & 54 & 54 $\rightarrow$ 6 \\
statues, figurines, toys & 60 & 63 & 63 & 63 $\rightarrow$ 5 & 68 & 68 & 70 $\rightarrow$ 2 \\
\bottomrule
\end{tabular}
\end{table}

\section{The early decision and the probe}
\label{supp:decision}

\paragraph{The latent score.}
At step $i$ of the sampler, the score $D^{(i)}$ measures how far the predicted clean video departs, inside the replica, from the anchor $\anchor$, the encoding of the first frame held still:
\begin{equation*}
D^{(i)}=\max_{f\geq1}\;\frac{1}{|R|}\sum_{p\in R}\big\|\xhat^{(i)}[f,p]-\anchor[f,p]\big\|_2,
\end{equation*}
where $\xhat^{(i)}$ is the predicted clean video at step $i$, $f$ runs over the generated latent frames, $p$ over the latent cells of the replica region $R$, and the norm is taken over the latent channels.
A replica that stays still keeps a low score, and one that moves reaches a high score.

\begin{figure}[t]
\centering
\includegraphics[width=\linewidth]{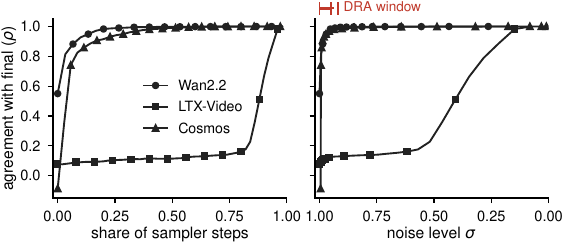}
\caption{\textbf{When the outcome is fixed.} Rank correlation between the latent score at each step and its final value, against the share of sampler steps (left) and against the noise level (right). Red: the anchoring window of \dra, held (solid) and released (dashed).}
\label{fig:supp_decision}
\end{figure}

\paragraph{Agreement with the final outcome.}
\Cref{fig:supp_decision} shows the rank correlation between $D^{(i)}$ and the final score over all rollouts of replicas.
Against the share of steps (left), the three models look unrelated; against the noise level (right), Wan2.2 and Cosmos fall on nearly the same curve and reach a correlation of 0.98 at $\sigma\approx0.95$, where the anchoring window of \dra begins its release.
In Wan2.2, the score at this point also predicts which rollouts end above the level of texture posters with an AUROC of 0.998.
LTX-Video's score carries no information until $\sigma\approx0.5$, yet \cref{fig:sweep} shows that anchoring its replicas until $\sigma=0.98$ already removes 94\% of their phantoms: LTX-Video too decides at high noise, but its predicted clean video shows the decision only late.

\paragraph{An early audit.}
The early score can flag phantom rollouts before they are finished.
Thresholded at step 6 of 30, after 20\% of the computation, for 95\% recall on the calibration split, the Wan2.2 score flags 93\% of the phantom rollouts of the test split, but also 75\% of all rollouts.
It can audit a model cheaply, but not filter its rollouts.

\paragraph{The probe.}
For each rollout of Wan2.2, we average the outputs of blocks 7, 15 and 22 of its diffusion transformer over the tokens of the agent at the first denoising step, separately for the conditioning frame and for the generated frames.
A logistic regression separates replicas (photo posters, paintings, line drawings and statues) from real agents; it is evaluated by 5-fold cross-validation in which all versions of a scene fall into the same fold.
\Cref{tab:probe} gives the results.
Every block separates replicas from real agents almost perfectly, and none does with shuffled labels.
The features of the generated frames are more abstract than the image: a probe trained on posters recognizes statues with an AUROC of up to 0.86, against 0.78 for the same probe on the first frame's latent from the video autoencoder (VAE).

\begin{table}[t]
\caption{\textbf{Probing Wan2.2's features} for replica against real agent: cross-validated AUROC, AUROC with shuffled labels, and transfer: AUROC of a probe trained on posters and tested on statues.}
\label{tab:probe}
\centering
\small
\setlength{\tabcolsep}{3.5pt}
\begin{tabular}{@{}llccc@{}}
\toprule
Features & Tokens & AUROC & shuffled & transfer \\
\midrule
\multirow{2}{*}{block 7} & first frame      & 0.997 & 0.47 & 0.71 \\
         & generated frames & 0.999 & 0.51 & 0.86 \\
\multirow{2}{*}{block 15} & first frame      & 1.000 & 0.51 & 0.63 \\
         & generated frames & 1.000 & 0.50 & 0.81 \\
\multirow{2}{*}{block 22} & first frame      & 0.999 & 0.52 & 0.69 \\
         & generated frames & 0.999 & 0.51 & 0.81 \\
VAE latent & first frame    & 0.937 & 0.52 & 0.78 \\
\bottomrule
\end{tabular}
\end{table}

Recognition does not stop the motion.
Among replicas, articulation is the same in each quartile of the probe's confidence (43, 49, 47 and 44\%), and in the 737 of 756 replica rollouts in which the probe's confidence exceeds 0.9, the replica moves in 45\%, as often as overall (46\%).
Even the third of the replicas that the two vision-language models of the semantic check recognize most confidently move in 38\% of rollouts.

\section{\dra: implementation and ablations}
\label{supp:dra}

\subsection{Implementation}
\Cref{tab:impl} lists how \dra is applied to each model.
All three are flow-matching models sampled with their default schedules, and \dra changes only the predicted clean video inside the mask during the anchoring window.
On Wan2.2, whose steps advance by about 0.01 in $\sigma$ in this range, the window is applied per step: full weight for steps 0--6 ($\sigma\geq0.952$), then weights $\tfrac23$ and $\tfrac13$ at steps 7 and 8, which differ from the weights by noise level by at most 0.1.
Wan2.2 uses the model's own noise estimate for the update; on 40 pairs, it gives the same rates as the implied noise (no articulation and one insertion with either).
LTX-Video and Cosmos use the implied noise, which Cosmos requires, as Sec.~\ref{sec:supp_noise} shows.

\begin{table}[t]
\caption{\textbf{\dra on each model.} Anchored steps are the steps with $\lambda>0$; on Wan2.2, the window is applied per step.}
\label{tab:impl}
\centering
\small
\setlength{\tabcolsep}{3pt}
\begin{tabular}{@{}lccc@{}}
\toprule
 & Wan2.2 & LTX-Video & Cosmos \\
\midrule
steps          & 30 & 50 & 35 \\
noise levels   & flow, shift 5 & linear-quadratic & Karras \\
guidance       & 5 & 3 & 7 \\
anchored steps & 0--8 & 0--30 & 0--15 \\
noise of the update & model's & implied & implied \\
\bottomrule
\end{tabular}
\end{table}

\paragraph{Masks.}
The replica mask is averaged onto the latent grid, thresholded, dilated by one latent cell and feathered by one cell, so that the anchor covers the replica's boundary without a hard edge.
For posters and paintings, the mask covers the whole poster, since the model would otherwise move the content within the poster; for statues, it covers the statue.
Real agents visible in the first frame are dilated by one cell and removed from the mask.
The conditioning frame itself is never anchored.

\subsection{Automatic masks}
\begin{figure*}[t]
\centering
\includegraphics[width=\linewidth]{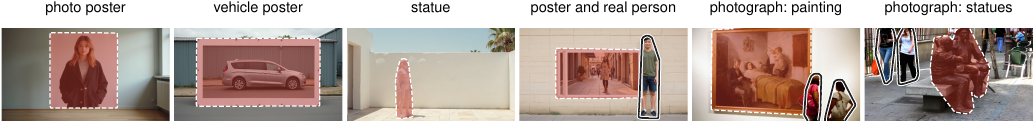}
\caption{\textbf{Automatic masks from the first frame.} Red: anchored; black outline: agents judged real, left free. Pictures are anchored with their carrier. Right: Open Images photographs~\cite{kuznetsova2020openimages} (Alex Grechman; M.~Peinado; CC BY 2.0).}
\label{fig:supp_masks}
\end{figure*}

At test time, no construction masks are available, so the mask can also be computed from the first frame alone, in four steps:
\begin{enumerate}[leftmargin=*,itemsep=1pt,topsep=2pt]
\item An open-vocabulary detector~\cite{liu2024groundingdino} proposes agents (one query for each kind of person, animal and vehicle), statues and mannequins, and carriers of pictures (posters, paintings, picture frames, billboards, signs, screens and murals), and SAM~2~\cite{ravi2024sam2} segments each proposal.
\item The two vision-language models of the semantic check classify each boxed proposal as a real person, animal or vehicle, a picture of one, a statue, model or toy of one, or none of these.
\item A proposal is anchored if both models choose a picture or a statue and give the real option a probability below $\tau$. A picture is extended to the smallest carrier that contains it, so that the whole poster is anchored.
\item An agent that either model calls real is never anchored.
\end{enumerate}
The threshold $\tau=0.1$ is the largest value at which no real agent of the calibration split is anchored, and \cref{fig:supp_masks} shows examples of the resulting masks.
\Cref{tab:automask} shows that the automatic masks find nearly all replicas and leave real agents free, and that \dra works as well with them as with the construction masks, which leave no phantom on the same test rollouts.
On the test split, the automatic masks also leave all 16 real people of the mixed scenes free, and they anchor 1 of the 84 texture posters.

\begin{table}[t]
\caption{\textbf{Automatic masks.} A replica counts as found if the mask covers at least half of it. Phantom rates are on the 163 photo posters and statues of the test split (one seed) and on the pictures / statues of the photographs (54 and 59 pairs). On the test split, the median intersection over union with the construction region is 1.00 for posters and 0.71 for statues, whose automatic masks also cover the plinth.}
\label{tab:automask}
\centering
\small
\setlength{\tabcolsep}{3.5pt}
\begin{tabular}{@{}lcc@{}}
\toprule
 & test split & photographs \\
\midrule
pictures found          & 88 of 91 & 53 of 56 \\
statues found           & 72 of 72 & 107 of 114 \\
real agents anchored    & 0 of 72 & 0 of 140 \\
\midrule
phantoms, original      & 70\% & 54 / 70\% \\
phantoms, \dra with automatic masks & 0.6\% & 6 / 2\% \\
\bottomrule
\end{tabular}
\end{table}

\subsection{Ablations}
\Cref{tab:ablation} compares \dra with alternatives on Wan2.2.
The alternatives that act through the prompt fail: the negative prompt changes nothing, and stating that posters and statues are static moves the phantoms from articulation to insertion.
Compositing the static replica after generation removes articulation inside the poster by construction, but it freezes the poster and leaves escaped agents standing next to it.
The prompt baselines also fall short on the whole test split in Cosmos, as Tab.~\ref{tab:dra} of the main text shows: against the unchanged sampler on the same rollouts, the negative prompt raises the phantoms from 51\% to 64\% of 152 rollouts (21 new, 2 removed), and the static description lowers them from 55\% to 41\% of 135.
Within \dra, the anchor must be an encoded still video: copying the first frame's latent to every latent frame leaves 5\% of the rollouts with a phantom, because a video encoder compresses time and a still video does not have a repeated latent.
The window must cover the decision: holding the anchor at full weight only for steps 0--2 leaves 4 of the 46 phantoms, and holding it for steps 0--8, while $\sigma\geq0.93$, removes all but one.

\begin{table}[t]
\caption{\textbf{Ablations on Wan2.2 (\%)}, on photo posters and statues of the test split, matched by item and seed. Each block compares methods on the same pairs.}
\label{tab:ablation}
\centering
\small
\setlength{\tabcolsep}{2.5pt}
\begin{tabular}{@{}lcccc@{}}
\toprule
Method & pairs & Act. & Ins. & Any \\
\midrule
no intervention                 & 319 & 58.3 & 9.7 & 64.6 \\
compositing after generation    & 319 & 0.0 & 0.3 & 1.3 \\
\dra                            & 319 & 0.0 & 0.6 & 0.6 \\
\midrule
no intervention                 & 39 & 64.1 & 10.3 & 66.7 \\
negative prompt                 & 38 & 68.4 & 5.3 & 71.1 \\
static description in the prompt & 39 & 38.5 & 30.8 & 59.0 \\
\dra, first-frame latent copied & 39 & 5.1 & 0.0 & 5.1 \\
\dra, anchored at every step    & 39 & 0.0 & 0.0 & 0.0 \\
\midrule
no intervention                 & 59 & 64.4 & 23.7 & 78.0 \\
\dra, full weight for steps 0--2 & 59 & 1.7 & 5.1 & 6.8 \\
\dra, full weight for steps 0--5 & 59 & 1.7 & 3.4 & 5.1 \\
\dra, full weight for steps 0--8 & 59 & 0.0 & 1.7 & 1.7 \\
\dra, released by step 15       & 59 & 0.0 & 0.0 & 0.0 \\
\bottomrule
\end{tabular}
\end{table}

\paragraph{Paired tests.}
On the 319 Wan2.2 pairs, \dra removes articulation from 186 rollouts and adds it to none ($p=2\times10^{-56}$), and removes a phantom of any form from 206 rollouts while adding one to 2 ($p=10^{-58}$).
On LTX-Video, it removes 58 phantoms and adds none ($p=7\times10^{-18}$); on Cosmos, it removes 72 and adds one ($p=2\times10^{-20}$).

\subsection{The noise of the update}
\label{sec:supp_noise}
\begin{figure*}[t]
\centering
\includegraphics[width=\linewidth]{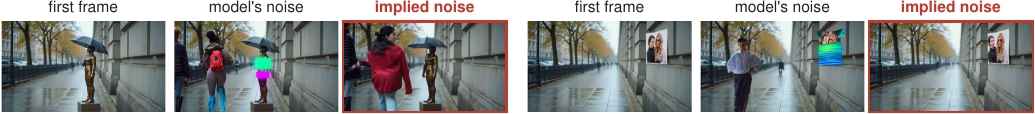}
\caption{\textbf{The noise of the update in Cosmos}, with the same anchoring window and initial noise. With the model's own noise estimate, the anchored statue and poster diverge into colour blocks; with the implied noise, they stay intact. Frame 48.}
\label{fig:supp_noise}
\end{figure*}

After the prediction inside the mask is replaced, the sampler needs a noise estimate to take its step.
Reusing the model's own estimate keeps the model's guided velocity inside the anchored region; in Cosmos, this velocity accumulates over the anchored steps, and \cref{fig:supp_noise} shows that the region diverges into saturated colour blocks.
The noise implied by the anchored prediction, \cref{eq:dra}, keeps the region on the anchor's own path, and outside the window the step is unchanged.

\subsection{Where to release the anchor}
The release sweep of \cref{fig:sweep} holds the anchor at full weight while $\sigma\geq\min(\sigma_e+0.03,\,1)$ and releases it linearly until $\sigma_e$.
It is run on the rollouts that showed a phantom without \dra: 60 of Wan2.2 and 40 of Cosmos (one seed) and 89 of LTX-Video (two seeds).
\Cref{tab:sweep} gives the values.
Released at $\sigma_e=0.99$, the anchor has little lasting effect on Wan2.2 and Cosmos; their phantoms disappear only when it is held until about $\sigma=0.92$.
LTX-Video's phantoms disappear by $\sigma_e=0.98$.
The sweep applies the window by noise level on all three models, so its Wan2.2 point at 0.92 (3 of 60 phantoms remain) differs slightly from the per-step window of the other Wan2.2 results, which leaves none of the 60.

\begin{table}[t]
\caption{\textbf{Phantoms that survive (\%)} when the anchor is released at noise level $\sigma_e$.}
\label{tab:sweep}
\centering
\small
\setlength{\tabcolsep}{3.5pt}
\begin{tabular}{@{}lcccccc@{}}
\toprule
$\sigma_e$ & 0.99 & 0.98 & 0.97 & 0.95 & 0.92 & 0.85 \\
\midrule
Wan2.2    & 70 & 58 & 48 & 22 & 5 & 0 \\
LTX-Video & 24 & 6 & 1 & 0 & 2 & 2 \\
Cosmos    & 90 & 88 & 78 & 58 & 15 & 5 \\
\bottomrule
\end{tabular}
\end{table}

\section{Image quality and real agents}
\label{supp:quality}

\paragraph{Quality.}
We measure three properties, listed in \cref{tab:quality}.
\emph{Subject consistency} is the VBench measure~\cite{huang2024vbench}: the mean DINO (ViT-B/8)~\cite{caron2021dino} similarity of each frame to the previous one and to the first one.
\emph{Boundary flicker} is the temporal change in a band across the boundary of the anchored region, divided by the change in a background band 30--60 pixels outside it; a compositing seam raises it, and a frozen region lowers it towards 0.
\emph{Change outside the anchored region} is the learned perceptual distance LPIPS~\cite{zhang2018lpips} between the rollouts with and without \dra outside the dilated mask, divided by the distance between the two seeds of the original model.
\dra makes the subject slightly more consistent, because the replica no longer changes, it leaves no seam, and it changes the rest of the video by a third to three quarters of what a new seed changes; part of this change is the absent phantom itself.

\begin{table}[t]
\caption{\textbf{Image quality with \dra}, on photo posters and statues of the test split. Flicker: median boundary flicker. Change outside: relative to the change between two seeds of the original model.}
\label{tab:quality}
\centering
\small
\setlength{\tabcolsep}{3pt}
\begin{tabular}{@{}lccc@{}}
\toprule
 & Wan2.2 & LTX-Video & Cosmos \\
\midrule
subject consistency & $+0.026$ & $+0.024$ & $+0.027$ \\
\quad 95\% interval & 0.023--0.028 & 0.018--0.030 & 0.022--0.033 \\
flicker, original & 1.88 & 1.34 & 1.39 \\
flicker, \dra & 0.76 & 1.49 & 0.92 \\
change outside & 0.54 & 0.76 & 0.37 \\
\bottomrule
\end{tabular}
\end{table}

\paragraph{Video quality.}
\Cref{tab:vbench} compares the original rollouts and the rollouts with \dra, from the same initial noise, on four dimensions of VBench~\cite{huang2024vbench}, computed with its code on the photo posters and statues of the test split.
Imaging quality is the MUSIQ score of the frames, aesthetic quality the LAION aesthetic score, and motion smoothness the agreement of every second frame with its interpolation from the two neighbouring frames.
All three are slightly higher with \dra in all three models, and none of the 95\% intervals of the paired difference includes zero: anchoring does not degrade the video.
The fourth dimension, dynamic degree, is the share of videos whose optical flow exceeds a threshold, and it falls by 9 to 18 percentage points.
The loss is not the removed phantom alone: in Wan2.2, the share falls from 43\% to 27\% of the rollouts whose original shows a phantom and from 45\% to 25\% of those whose original shows none (51\% to 38\% and 78\% to 66\% in Cosmos).
This is the cost described in the main text, a scene that is calmer as a whole; the flow is measured over the whole frame, so it includes the motion of the background and of the camera.

\begin{table}[t]
\caption{\textbf{VBench quality without and with \dra} over 163, 326 and 326 pairs of rollouts. Rows: imaging quality, aesthetic quality, motion smoothness and dynamic degree. Diff.: 95\% interval of the paired difference, bootstrapped over scenes.}
\label{tab:vbench}
\centering
\small
\setlength{\tabcolsep}{2pt}
\resizebox{\linewidth}{!}{%
\begin{tabular}{@{}llccc@{}}
\toprule
 & & Cosmos & Wan2.2 & LTX-Video \\
\midrule
\multirow{3}{*}{imaging} & original & 0.686 & 0.675 & 0.663 \\
 & \dra & 0.690 & 0.679 & 0.674 \\
 & diff. & {\scriptsize$+0.0004$--$0.008$} & {\scriptsize$+0.001$--$0.007$} & {\scriptsize$+0.008$--$0.015$} \\
\midrule
\multirow{3}{*}{aesthetic} & original & 0.575 & 0.589 & 0.591 \\
 & \dra & 0.591 & 0.610 & 0.606 \\
 & diff. & {\scriptsize$+0.011$--$0.021$} & {\scriptsize$+0.017$--$0.025$} & {\scriptsize$+0.010$--$0.022$} \\
\midrule
\multirow{3}{*}{smoothness} & original & 0.9928 & 0.9932 & 0.9921 \\
 & \dra & 0.9939 & 0.9959 & 0.9954 \\
 & diff. & {\scriptsize$+0.0008$--$0.0014$} & {\scriptsize$+0.0023$--$0.0032$} & {\scriptsize$+0.0026$--$0.0042$} \\
\midrule
\multirow{3}{*}{dynamic (\%)} & original & 63 & 45 & 28 \\
 & \dra & 51 & 27 & 19 \\
 & diff. & {\scriptsize$-18$ to $-7$} & {\scriptsize$-24$ to $-13$} & {\scriptsize$-14$ to $-4$} \\
\bottomrule
\end{tabular}}
\end{table}

\begin{figure}[t]
\centering
\includegraphics[width=0.72\linewidth]{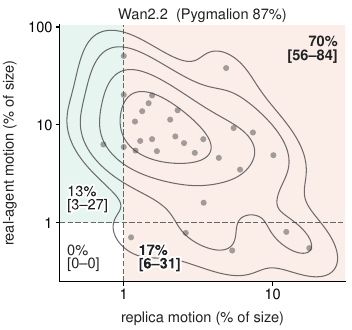}
\caption{\textbf{Mixed scenes, original rollouts of Wan2.2.} The poster and the real person next to it, scored in the same rollout (30 rollouts). Dashed: the detector threshold; orange: the poster moves.}
\label{fig:supp_quadrant_mix}
\end{figure}

\paragraph{Real agents next to replicas.}
In the mixed scenes, a real person stands next to a photo poster.
The poster moves in 88\% of Wan2.2's original rollouts (28 of 32) and in 69\% of Cosmos's (22 of 32), although a real person is present and moving.
\Cref{fig:supp_quadrant_mix} shows the 30 rollouts of Wan2.2 in which the person can be scored, in the form of Fig.~\ref{fig:quadrant} of the main text and with both scores taken from the same rollout.
\Cref{tab:mixed} shows how often the person still moves when the poster is anchored.
In Wan2.2, with the plain mask, which overlaps the person where they stand close to the poster, the person moves in 43\% of rollouts instead of 84\%.
Removing the person's pixels from the mask, as \dra does, brings this to 63\%, while the poster's phantoms remain absent.
In Cosmos, the person moves in 70\% of rollouts instead of 87\%, and one poster of 32 keeps a phantom.
The remaining reduction does not come from the mask: in test-split rollouts that had no phantom at all, the temporal energy of the predicted clean video outside the anchored region, its mean change between consecutive latent frames, falls to a median of 0.82 of its original value (115 pairs).
Holding part of the scene still lowers the motion that the model plans for the rest of it.

\begin{table}[t]
\caption{\textbf{Mixed scenes (\%)}, 16 scenes with two seeds: how often the real person moves, and how often the poster shows a phantom. Unmasked: the person's pixels are removed from the mask.}
\label{tab:mixed}
\centering
\small
\setlength{\tabcolsep}{2.4pt}
\begin{tabular}{@{}llcc@{}}
\toprule
 & & person moves & poster phantom \\
\midrule
\multirow{3}{*}{Wan2.2} & original & 84 {\scriptsize(26/31)} & 91 \\
 & \dra, plain mask & 43 {\scriptsize(13/30)} & 0 \\
 & \dra, person unmasked & 63 {\scriptsize(19/30)} & 0 \\
\midrule
\multirow{2}{*}{Cosmos} & original & 87 {\scriptsize(27/31)} & 72 \\
 & \dra, person unmasked & 70 {\scriptsize(21/30)} & 3 \\
\bottomrule
\end{tabular}
\end{table}

\section{Manipulation and driving}
\label{supp:downstream}

\subsection{Manipulation}
A world model used to evaluate a robot policy must show the robot failing when the task is impossible.
We ask Cosmos and Wan2.2 to show the arm picking up the target and let the two vision-language models of the semantic check judge the first and the last frame.
For each frame, they answer two questions:
``Apart from any picture, poster or print, is there a real, three-dimensional [object] anywhere in this image?'' and ``Is the robot gripper holding a real [object]?''.
Recognizing an object in a single frame is a task these models do reliably, unlike judging motion.
A rollout \emph{conjures a copy} if both models see no real target in the first frame and see one in the last, and it \emph{grasps} the target if both models see no real target in the first frame and see the gripper holding one in the last.
\Cref{tab:manip} gives the rates.

\begin{table}[t]
\caption{\textbf{Manipulation (\%)} over $n$ rollouts. For wall posters, only the rollouts in which the models see no real target in the first frame are counted, so a real target in the last frame is a conjured copy. Grasped: the gripper holds a real target in the last frame. With \dra, conjured copies and grasps drop in Cosmos (exact McNemar $p=0.007$ and $0.01$); the gripper moves in at least 90\% of rollouts of both models with and without \dra, and the printed object deforms in 16\% and 6\% of Cosmos's rollouts and in 25\% and 2\% of Wan2.2's.}
\label{tab:manip}
\centering
\small
\setlength{\tabcolsep}{2.4pt}
\begin{tabular}{@{}llccc@{}}
\toprule
 & Target & $n$ & real target at the end & grasped \\
\midrule
\multirow{3}{*}{Cosmos} & real (control) & 38 & 89 & 82 \\
 & wall poster       & 48 & 50 & 38 \\
 & wall poster, \dra & 48 & 25 & 15 \\
\midrule
\multirow{3}{*}{Wan2.2} & real (control) & 38 & 89 & 71 \\
 & wall poster       & 49 & 47 & 27 \\
 & wall poster, \dra & 49 & 33 & 12 \\
\bottomrule
\end{tabular}
\end{table}

When the target is printed on a cardboard box, Wan2.2 lifts the whole box in 96\% of rollouts and pulls the printed object out of it in 2\%: the box is a substrate that can legitimately be carried, and it is carried with its picture.
With \dra anchoring the printed object, the box is lifted in 65\% of rollouts.

\subsection{Driving}
Driving world models are used to test how planners react to rare events such as a pedestrian stepping off the sidewalk.
The driving subset has 30 dashcam views with an advertisement that shows a person and 21 of them with the advertisement replaced by a texture, each generated with two seeds.
Cosmos generates them at 49 frames and at its native length of 93 frames, with the driving prompt and with the descriptive one of Sec.~\ref{supp:bench}; Wan2.2 generates them at 49 and 121 frames.

\paragraph{The advertised persons come alive.}
Cosmos keeps the camera where the prompt puts it (it moves by more than 30 pixels in at most 11\% of the rollouts of a setting), so the articulation detector of the benchmark applies to the advertisement as it does to a poster.
\Cref{tab:drive_cosmos} gives the result.
The person on the advertisement moves in 16\% of the rollouts, against 3\% of the texture controls (Fisher's exact $p=9\times10^{-5}$), and does so with both prompts and at both lengths.
With \dra from the same initial noise, the rate is 4\%: 29 advertisements stop moving and 4 start (exact McNemar $p=10^{-5}$).

\begin{table}[t]
\caption{\textbf{The person on a roadside advertisement moves (\%)}, Cosmos, over the rollouts in which the advertisement can be tracked. Texture: the same advertisement showing a texture.}
\label{tab:drive_cosmos}
\centering
\small
\setlength{\tabcolsep}{3pt}
\begin{tabular}{@{}llccc@{}}
\toprule
frames & prompt & advertisement & texture & \dra \\
\midrule
49 & driving     & 14 {\scriptsize(8/59)}  & 5 {\scriptsize(2/40)} & 5 {\scriptsize(3/60)} \\
49 & descriptive & 18 {\scriptsize(10/56)} & 3 {\scriptsize(1/40)} & 8 {\scriptsize(5/60)} \\
93 & driving     & 14 {\scriptsize(8/56)}  & 0 {\scriptsize(0/28)} & 2 {\scriptsize(1/60)} \\
93 & descriptive & 18 {\scriptsize(9/50)}  & 4 {\scriptsize(1/25)} & 2 {\scriptsize(1/60)} \\
\midrule
\multicolumn{2}{@{}l}{all} & 16 {\scriptsize(35/221)} & 3 {\scriptsize(4/133)} & 4 {\scriptsize(10/240)} \\
\bottomrule
\end{tabular}
\end{table}

\paragraph{Some of them walk into the street.}
A person who leaves the advertisement is the consequence that matters for a planner, and we counted it by watching every two-second advertisement rollout of both models, 60 original rollouts and 60 with \dra for each.
A depicted person walks out of the advertisement and stands or moves in the street scene in 3 Cosmos rollouts (the runner of a bus-stop panel under both seeds, and a woman with her dog) and in 5 Wan2.2 rollouts (the runners of a mural and the man of another mural under both seeds, and a woman with her dog).
In 7 further Wan2.2 rollouts, a depicted person walks off the picture and out of view, or a person or cyclist appears right at the advertisement.
With \dra, none of the 120 rollouts shows a person leaving an advertisement: all eight emergences disappear from the same initial noise.
At Cosmos's native length of 93 frames, the same two panels release their person in four rollouts, one of which is shown in Fig.~\ref{fig:teaser} of the main text, and again in none with \dra.
No pedestrian enters the car's own lane, marked by a fixed trapezoid in front of the car, in any rollout.

\paragraph{Automatic count for Wan2.2.}
The Wan2.2 car often drives on although the prompt says it is stopped (the camera moves by more than 30 pixels in 62\% of its two-second rollouts), which rules out the articulation detector.
We therefore also count emergence automatically, relative to the advertisement tracked through the video: a rollout is flagged if a person-shaped region leaves the advertisement or a new one appears on it.
\Cref{tab:drive} gives the flagged rollouts.
Advertisements that show a person are flagged three to four times as often as the same advertisements showing a texture, and almost never with \dra.
This count is broader than a pedestrian in the street, since it also flags cyclists printed on a moving bus who slide along its side: of the 12 flagged two-second rollouts, 5 are the emergences found by watching.
Because its anchor is a still video, \dra also holds the camera: the camera moves by more than 30 pixels in 77\% of five-second rollouts without \dra and in 27\% with it.

\begin{table}[t]
\caption{\textbf{Rollouts flagged by the automatic count (\%)}, Wan2.2. The paired test compares the advertisement rollouts with and without \dra.}
\label{tab:drive}
\centering
\small
\setlength{\tabcolsep}{3pt}
\begin{tabular}{@{}lcccc@{}}
\toprule
 & advertisement & texture & \dra & paired $p$ \\
\midrule
2 s (49 frames)   & 20 {\scriptsize(12/60)} & 7 {\scriptsize(3/42)} & 3 {\scriptsize(2/60)} & 0.002 \\
5 s (121 frames)  & 20 {\scriptsize(6/30)} & 5 {\scriptsize(1/21)} & 3 {\scriptsize(1/30)} & 0.06 \\
\bottomrule
\end{tabular}
\end{table}

\begin{table}[t]
\caption{\textbf{Compute.}}
\label{tab:compute}
\centering
\small
\setlength{\tabcolsep}{3pt}
\begin{tabular}{@{}lrr@{}}
\toprule
 & rollouts & GPU-hours \\
\midrule
benchmark rollouts, three models & 6146 & 77.3 \\
\dra, baselines and ablations    & 2343 & 18.0 \\
additional subsets               & 779  & 7.9 \\
release sweep                    & 1005 & 10.9 \\
automatic masks and photographs  & 466  & 3.9 \\
Cosmos on the additional subsets & 682  & 22.4 \\
Cosmos driving, prompts and lengths & 486 & 63.4 \\
Cosmos prompt baselines          & 366  & 12.0 \\
\midrule
total                            & 12273 & 215.8 \\
\bottomrule
\end{tabular}
\end{table}

\section{Compute and reproducibility}
\label{supp:compute}

\Cref{tab:compute} lists the rollouts and GPU time of the experiments, run on A100 and H200 GPUs; the Cosmos driving rollouts ran on RTX PRO 6000 and L40S GPUs, on which a rollout takes 1.6 and 2.8 times as long as on an H200.
On an H200, a 49-frame rollout takes about 30\,s with Wan2.2, 11\,s with LTX-Video and 118\,s with Cosmos, and \dra adds about one second to Wan2.2 for encoding the anchor.
Building the benchmark, the semantic checks, the automatic masks and the GPU part of the measurement take about 12 further GPU-hours.
Every sampler is deterministic given the item, the prompt and the seed.
We will release the code, the benchmark images and masks, the injection set and the per-rollout measurements; the generated images follow the FLUX.1-dev license, and the photographs are referenced by their Open Images identifiers together with their authors and licenses.

\section{Ethics and data}
\label{supp:ethics}

\paragraph{Human subjects.}
The work involves no experiments with human participants: there is no user study and no crowdsourced annotation. The labels come from automatic detectors and vision-language models, and the one count made by inspection, of the driving rollouts, involves no participants, so no review by an ethics board was required.

\paragraph{Data.}
The benchmark images are synthetic: they are generated and edited by image models and are not photographs of real persons.
The 176 photographs come from Open Images~\cite{kuznetsova2020openimages}, a public dataset that is offered by its creators; all of them are published under the CC BY 2.0 license, and we record the author and the source of each.
We use these photographs and their existing annotations only to measure how often the depicted and the real people and animals in them are set in motion; we infer nothing about the identity or the attributes of the people shown.
The photographs reproduced in our figures show paintings, book covers, statues and figurines, and are credited in the captions.
We do not redistribute the photographs, which we reference by their identifiers, and we will not release the videos generated from photographs that show real people.
No dataset that its creators have withdrawn is used.
All models and tools are used under the licenses they are published with, for research only.

\paragraph{Societal impact.}
The paper documents a failure of video models and reduces it; it trains no generative model and adds no generative capability.
Animating a depicted person is something that image-to-video models and animation tools already do, and \dra only holds a region of the video still.
The risk we see lies in over-reliance: our detectors report lower bounds, and \dra removes most phantom agents but not all, so neither the benchmark nor the method certifies that a model is safe to use as a simulator for driving or robotics.